%% file: main.tex
\documentclass{article} 
\usepackage{iclr2027_conference,times}

\input{math_commands.tex}

\usepackage[hidelinks]{hyperref}
\usepackage{graphicx}
\usepackage{url}
\usepackage{amssymb}
\newtheorem{proposition}{Proposition}
\newtheorem{proof}{Proof}
\newtheorem{theorem}{Theorem}
\newtheorem{lemma}{Lemma}

\usepackage{wrapfig}
\usepackage{booktabs}
\usepackage{mathtools}
\usepackage{multirow}
\usepackage{tabularx}
\usepackage{algorithm}
\usepackage{algorithmic}

\title{Flow-Lag: Sensitivity-Aware Primal-Dual Optimization for Safe Flow Policies}

\author{Xuefeng Wang \\
Purdue University \\
West Lafayette, IN, USA \\
\texttt{wang6067@purdue.edu}
\And
Xinyi Tang \\
Purdue University \\
West Lafayette, IN, USA \\
\texttt{tang686@purdue.edu}
\And
Lei Zhang\thanks{Corresponding author.} \\
Purdue University \\
West Lafayette, IN, USA \\
\texttt{zhan5814@purdue.edu}
}
\iclrfinalcopy 
\begin{document}

\maketitle

\begin{abstract}
Flow-based policies can represent expressive action distributions and have recently shown strong performance in reinforcement learning.
However, enforcing safety constraints for flow-based policies remains challenging.
Most flow-policy optimization methods optimize surrogate objectives defined over the internal flow process, such as flow-matching or path-space objectives, rather than the deployed endpoint policy directly.
This creates a surrogate-endpoint mismatch in which the policy is optimized using surrogate objectives, while safety is ultimately determined by the endpoint actions executed in the environment.
We show that this mismatch can substantially weaken safety correction in primal-dual reinforcement learning.
Specifically, increasing the Lagrange multiplier can induce substantial changes in the flow policy while yielding only limited reductions in cost.
To address this issue, we propose \textbf{Flow-Lag}, a sensitivity-aware primal-dual framework that propagates endpoint cost information through the flow dynamics to measure the safety response of the actual policy update.
Flow-Lag uses this response to adapt the multiplier and calibrate the policy update, directly linking primal-dual correction to its endpoint effect. Across Safety-Gymnasium navigation and velocity-constrained Safe MuJoCo benchmarks, Flow-Lag achieves improved reward-safety performance over representative flow-based and conventional safe RL baselines.
\end{abstract}

\section{Introduction}
Flow-based policies have recently emerged as an expressive policy class in reinforcement learning (RL), enabling flexible modeling of complex action distributions \citep{reinflow, pirl, fpo, flow++}. 
Unlike conventional parametric policies that directly specify an action distribution, flow policies generate actions by transporting samples from a simple base distribution through a learned sequence of intermediate dynamics. 
This expressive transport-based parameterization has made flow policies increasingly attractive for challenging continuous-control problems. 
Despite rapid progress in flow-based RL, reliable safety enforcement for such policies remains largely underexplored.

\begin{figure*}[t]
    \centering
    \includegraphics[width=\textwidth]{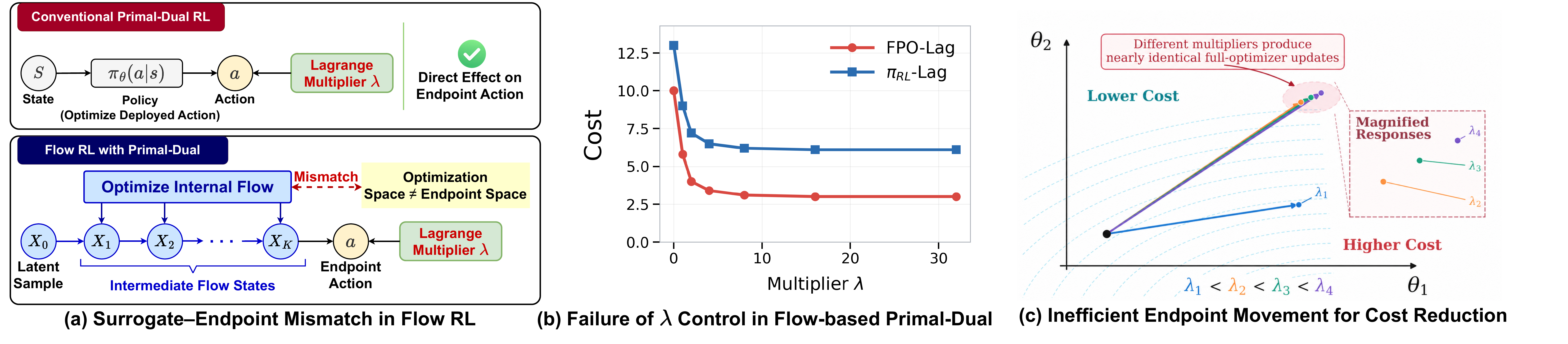}
    \vspace{-1.4em}
    \caption{
    Surrogate-endpoint mismatch in primal-dual flow RL.
    (a) Optimization acts on the internal flow process, whereas safety is evaluated at the endpoint.
    (b) Increasing the Lagrange multiplier can yield diminishing endpoint cost reduction.
    (c) The induced endpoint update may align poorly with the local cost-descent direction.
    }
    \label{fig:intro_motivation}
    \vspace{-15pt}
\end{figure*}

Among established approaches to constrained RL, primal--dual optimization is one of the most widely adopted, using a Lagrange multiplier to balance task reward against constraint violations during policy optimization~\citep{lag1,lag3,offpolicy_pd}. However, extending this paradigm to flow policies is nontrivial. For standard stochastic policies, primal-dual optimization acts directly on the policy likelihood, so increasing the cost penalty reshapes the distribution over executed actions toward lower-cost behavior. 
For flow policies, however, this direct correspondence is weakened because the likelihood of the deployed endpoint action is generally intractable, requiring policy optimization to rely on flow-matching, path-space, or related surrogate objectives defined over the internal transport process~\citep{fpo,pirl,reinflow}. Therefore, the constraint penalty imposed by the Lagrange multiplier acts first on the surrogate optimization process and only indirectly affects the deployed endpoint behavior, as illustrated in Fig.~\ref{fig:intro_motivation}. Consequently, increasing the cost penalty can substantially alter the internal flow update without producing a commensurate reduction in endpoint cost.
When the constraint remains violated, the primal-dual update continues to increase multiplier $\lambda$, causing the cost term to increasingly dominate the policy objective while providing little additional safety improvement. As a result, the optimization can become overly conservative and eventually unstable, while still failing to effectively reduce constraint violations.

To address this limitation, we propose \textbf{Flow-Lag}, a sensitivity-aware primal-dual framework for safe flow reinforcement learning. Flow-Lag propagates endpoint cost information backward through the flow dynamics to quantify how the actual policy optimizer update affects deployed safety behavior. This endpoint response provides the missing feedback between surrogate optimization and endpoint constraint satisfaction. Flow-Lag then uses this feedback in two complementary ways: it adapts the Lagrange multiplier according to the observed effectiveness of previous safety corrections, and it calibrates the magnitude of a cost-decreasing policy update before deciding whether a further increase in the multiplier is warranted. In this way, Flow-Lag closes the feedback loop between constraint violation, flow-policy optimization, and endpoint behavior, enabling more effective safety correction for flow policies.

We summarize our contributions as follows:
(1) We identify a fundamental optimization–behavior mismatch in primal-dual safe flow RL, where stronger constraint penalty does not necessarily translate into effective endpoint cost reduction.
(2) We propose Flow-Lag, a sensitivity-guided primal-dual framework that uses endpoint behavioral feedback to improve safety optimization for flow policies.
(3) We conduct extensive experiments on Safe MuJoCo velocity-control and Safety-Gymnasium navigation benchmarks, where Flow-Lag achieves improved reward–safety performance and training stability over flow-based safety baselines and representative safe RL methods.

\section{Related Work}
\subsection{Flow-based Policy in Reinforcement Learning}
Flow matching learns a velocity field that transports samples from a simple base distribution toward a target distribution \citep{flow1, flow2, flow3, flow4}. Early flow RL work primarily focused on enabling policy-gradient optimization despite the intractable endpoint likelihood of flow policies \citep{flow5, flow6, flow7, fpo}. ReinFlow injects learnable stochasticity into the deterministic flow process, converting denoising into a tractable Markov process for likelihood-based policy optimization~\citep{reinflow}. Similarly, $\pi_{\mathrm{RL}}$ introduces stochastic flow formulations for online reinforcement learning of flow-based vision-language-action policies~\citep{pirl}. Rather than recovering an explicit likelihood, Flow Policy Optimization (FPO) constructs an advantage-weighted policy surrogate directly from conditional flow matching losses, thereby enabling PPO-style optimization without evaluating the endpoint action density~\citep{fpo}. Safety for flow-based policies remains considerably less explored. 
Another line of research explores related distributional policy
optimization approaches. Rather than directly optimizing
a likelihood-ratio surrogate, these methods construct
value-guided target action distributions and fit
generative policies to the resulting targets.
Epi-Flow \citep{epi-flow} adopts an offline RL setting,
using epigraph-guided policy extraction and conditional
flow matching to learn a flow policy from offline data.
SafeFlowMatcher combines flow matching with control barrier functions to enforce safety during trajectory generation~\citep{safeflowmatcher}.  Safe Flow Q-Learning extends flow-based offline RL with a reachability-inspired safety value function and a one-step flow actor, targeting offline constrained control~\citep{safe_flow_q}. In this work, we investigate safe reinforcement learning with primal-dual optimization for flow-based policies, with a particular focus on understanding and addressing the mismatch between internal flow optimization and the safety behavior of the deployed policy.

\subsection{Primal-Dual Methodology}
Safe reinforcement learning has been widely studied in safety-related control problems \citep{crpo, lyapunov, deepsafempc, saferl_1, safe2}. Primal-dual methods provide a general framework for constrained reinforcement learning by formulating safety requirements as constraints in a constrained Markov decision process (CMDP) \citep{lag1,lag2,lag3,lag4}. 
Subsequent studies have improved the stability and constraint satisfaction of primal-dual learning through PID-style multiplier control, conservative natural-gradient updates, adaptive primal-dual learning rates, and related regularization or penalty mechanisms \citep{lag3}. 
Despite these advances, primal-dual optimization remains sensitive to the coupling between the dual update and the induced primal policy response, and inappropriate multiplier dynamics can lead to constraint oscillation and excessive conservatism \citep{adaptive-lag}.
More recent work has explored sensitivity-aware constrained optimization, such as CSPO, which uses local constraint sensitivity to improve policy correction~\citep{cspo}, while ALGD extends primal-dual optimization to diffusion policies through an augmented Lagrangian formulation~\citep{algd}. 
In contrast, our work focuses on the surrogate-endpoint mismatch specific to flow policies and introduces endpoint sensitivity feedback to improve how primal-dual constraint penalty translates into deployed action.

\section{Preliminaries}

\subsection{CMDPs and Primal-Dual Optimization}

We consider a constrained Markov decision process (CMDP) problem \citep{cmdp} defined by the tuple $\mathcal{M}=(\mathcal{S},\mathcal{A},P,r,c,\rho_0,\gamma)$,
where $\mathcal{S}$ and $\mathcal{A}$ denote the state and action spaces,
$P$ is the transition dynamics, $r:\mathcal{S}\times\mathcal{A}\rightarrow\mathbb{R}$ is the reward function,
$c:\mathcal{S}\times\mathcal{A}\rightarrow\mathbb{R}_{\geq 0}$ is the cost function, $\rho_0$ is the initial-state distribution, and $\gamma\in(0,1)$ is the discount factor. Given a policy $\pi$, let
$\tau=(s_0,a_0,s_1,a_1,\ldots)$ denote a trajectory generated by
$s_0\sim\rho_0$, $a_t\sim\pi(\cdot\mid s_t)$, and
$s_{t+1}\sim P(\cdot\mid s_t,a_t)$.
Its expected discounted reward and cost are
\begin{equation}
J_R(\pi)
=
\mathbb{E}_{\tau\sim\pi}
\left[
\sum_{t=0}^{\infty}\gamma^t r(s_t,a_t)
\right],
\qquad
J_C(\pi)
=
\mathbb{E}_{\tau\sim\pi}
\left[
\sum_{t=0}^{\infty}\gamma^t c(s_t,a_t)
\right].
\label{eq:reward_cost_return}
\end{equation}
The safe reinforcement learning objective is
\begin{equation}
\max_{\pi}\; J_R(\pi)
\qquad
\text{s.t.}\qquad
J_C(\pi)\leq d,
\label{eq:cmdp}
\end{equation}
where $d$ denotes the prescribed safety budget. We further denote the reward and cost action-value functions under
$\pi$ by
$
Q_R^{\pi}(s,a)
=
\mathbb{E}_{\pi}
\left[
\sum_{t=0}^{\infty}\gamma^t r(s_t,a_t)
\,\middle|\,
s_0=s,\;a_0=a
\right],
Q_C^{\pi}(s,a)
=
\mathbb{E}_{\pi}
\left[
\sum_{t=0}^{\infty}\gamma^t c(s_t,a_t)
\,\middle|\,
s_0=s,\;a_0=a
\right].
$

In practical policy optimization, we consider a differentiable $\pi_{\theta}$ parameterized by $\theta$. Primal-dual methods address this constrained problem through the Lagrangian \citep{duality}
\begin{equation}
\mathcal{L}(\theta,\lambda)
=
J_R(\pi_\theta)
-
\lambda\bigl(J_C(\pi_\theta)-d\bigr),
\qquad \lambda\geq 0,
\label{eq:lagrangian}
\end{equation}
where $\lambda$ controls the penalty on constraint violation. Primal-dual optimization alternates between updating the policy parameters under the current multiplier and updating the multiplier through projected dual ascent \citep{Nonlinear}
\begin{equation}
\lambda_{k+1}
=
\left[
\lambda_k
+
\eta_\lambda
\bigl(J_C(\pi_{\theta_k})-d\bigr)
\right]_+,
\label{eq:dual_update}
\end{equation}
where $k$ indexes training iterations, $\eta_\lambda>0$ is the dual
learning rate, and $[x]_+=\max\{x,0\}$.
Thus, constraint violations increase the safety penalty, while costs
below the budget allow it to decrease.

\subsection{Flow Policies}

In this work, we instantiate $\pi_\theta$ as a flow-based policy using a continuous-time transport process that maps samples from a base distribution $p_0$ to actions \citep{adjoint, flow_match, Ffjord}. For each environment state $s_t$, we sample a base-noise variable $z_t \sim p_0$, where $p_0$ denotes a simple base distribution such as
$\mathcal{N}(0,I)$, and evolve a flow state $x_\sigma$ according to the state-conditioned velocity field $v_\theta$
\begin{equation}
\frac{d x_\sigma}{d\sigma}
=
v_\theta(x_\sigma,\sigma;s_t),
\qquad
x_0=z_t,
\qquad
\sigma\in[0,1],
\label{eq:flow_ode}
\end{equation}
where $\sigma$ denotes the flow time. The deployed action is given by the endpoint of this transport process
\begin{equation}
    z_t \sim p_0,
    \qquad
    a_t = x_1 = F_\theta^t(s_t,z_t),
    \qquad
    a_t \sim \pi_\theta(\cdot\mid s_t).
\label{eq:flow_policy}
\end{equation}
Here, $F_\theta$ denotes the transport map induced by integrating
Eq.~\ref{eq:flow_ode}. Thus, the endpoint policy $\pi_\theta(\cdot\mid s_t)$ is the distribution induced by transporting $z_t\sim p_0$ through $F_\theta^t(s_t,\cdot)$. In practice, the continuous flow is evaluated through a finite-step numerical integration. For clarity, consider a $K$-step explicit Euler discretization
\begin{equation}
    x_{j+1}
    =
    x_j
    +
    h\,v_\theta^j(x_j,\sigma_j;s_t),
    \qquad
    j=0,\ldots,K-1,
\label{eq:discrete_flow}
\end{equation}
where $h$ denotes the integration step size, and the deployed action is
$a_t=x_K$. 

To characterize this propagation, consider a differentiable scalar
endpoint quantity $\Phi(a_t)$. A perturbation to an intermediate flow
velocity changes the next flow state and subsequently propagates through
the remaining integration steps to the endpoint. This dependence can be
computed efficiently using a discrete adjoint \citep{adjoint}. Define
\begin{equation}
    q_j
    \triangleq
    \nabla_{x_j}\Phi(a_t),
    \qquad a_t=x_K,
\label{eq:generic_adjoint_def}
\end{equation}
with terminal condition $q_K=\nabla_{a_t}\Phi(a_t)$. By the chain rule, the
adjoint propagates backward according to
\begin{equation}
    q_j
    =
    \left(
        I
        +
        h
        \frac{\partial v_\theta^j(x_j,\sigma_j;s_t)}
             {\partial x_j}
    \right)^\top
    q_{j+1}.
\label{eq:generic_adjoint}
\end{equation}

Flow-based RL methods optimize the velocity field through
different surrogate objectives, avoiding direct evaluation
of the endpoint action likelihood. The corresponding conditional flow-matching (CFM) objective is
\begin{equation}
\mathcal L_{\mathrm{CFM}}(\theta)
=
\mathbb E_{s_t,a_t,z_t,\sigma}
\left[
\left\|
v_\theta(x_\sigma,\sigma;s_t)
-(a_t-z_t)
\right\|^2
\right].
\label{eq:cfm_objective}
\end{equation}

\textbf{Flow Policy Optimization (FPO).}
FPO \citep{fpo} constructs a surrogate likelihood
ratio $r_{\mathrm{FPO}}$ using the difference between the CFM losses
under the current and reference policies:
\begin{equation}
r_{\mathrm{FPO}}(\theta)
=
\exp\left(
{\mathcal L}_{\mathrm{CFM},
\theta_{\mathrm{old}}}(s_t,a_t)
-
{\mathcal L}_{\mathrm{CFM},
\theta}(s_t,a_t)
\right).
\label{eq:fpo_ratio}
\end{equation}
The surrogate is optimized using reward advantages.
For the constrained CMDP in Eq.~\ref{eq:cmdp},
we incorporate the cost advantage through
$ A_t^{\lambda}
=
 A_{R,t}
-
\lambda A_{C,t}$.

\textbf{$\pi_{\mathrm{RL}}$.}
Unlike FPO, $\pi_{\mathrm{RL}}$ \citep{pirl}
introduces stochasticity into the flow process
to enable likelihood-based policy optimization.
For a stochastic flow transition, the corresponding
likelihood ratio is
\begin{equation}
r_{\pi_{\mathrm{RL}}}(\theta)
=
\frac{
p_\theta(x_{j+1}\mid x_j,s_t)
}{
p_{\theta_{\mathrm{old}}}(x_{j+1}\mid x_j,s_t)
}.
\label{eq:pirl_ratio}
\end{equation}
Here, $p_\theta$ denotes the stochastic flow
transition density. Unlike FPO's CFM-based
surrogate, $\pi_{\mathrm{RL}}$ uses tractable
transition likelihoods for PPO-style
fine-tuning. In this work, we adopt its
state-conditioned, non-joint ratio formulation
for pretrained flow policies.

\section{Methodology}


\subsection{Surrogate-Endpoint Mismatch in Flow Policy Optimization}
\label{sec:analysis}

Primal-dual methods regulate safety by increasing the Lagrange multiplier when the current policy violates the constraints, thereby placing greater weight on cost reduction during policy optimization. Their effectiveness therefore depends on whether the increased weighting of the cost term is translated into deployed action that actually reduces cost. For flow policies, however, the policy optimizer does not update the deployed endpoint action directly. Instead, it updates the internal velocity field through a surrogate objective defined along the flow trajectory, and the endpoint action changes only as a consequence of integrating these modified internal dynamics. As a result, a larger multiplier may induce a substantial change in the internal flow update, but this may not translate into a comparably large change in the endpoint action or its resulting cost.

To further explain this mismatch, let
$g_C^{\mathrm{end}}=\nabla_\theta J_C(\pi_\theta)$
denote the true endpoint-cost gradient and
$g_C^{\mathrm{sur}}=\nabla_\theta
\mathcal L_C^{\mathrm{sur}}(\theta)$
the cost-related surrogate gradient.
In the cost-dominated regime, consider a local
surrogate update $\Delta\theta=-\eta g_C^{\mathrm{sur}}$.
Applying a first-order Taylor expansion gives
\begin{equation}
\Delta J_C= J_C(\pi_{\theta+\Delta\theta})
   -J_C(\pi_\theta)\approx
\nabla_\theta J_C(\pi_\theta)^\top\Delta\theta=
-\eta(g_C^{\mathrm{end}})^\top
g_C^{\mathrm{sur}}.
\label{eq:gradient_alignment}
\end{equation}

Unlike direct endpoint-cost optimization,
where $\Delta J_C\approx
-\eta\|g_C^{\mathrm{end}}\|^2\leq 0$,
surrogate optimization does not guarantee positive
gradient alignment. Thus, even a substantial
surrogate update may yield little endpoint-cost
reduction.


\begin{wrapfigure}{r}{0.58\textwidth}
    \centering
    \vspace{-8pt}
    \includegraphics[width=0.56\textwidth]{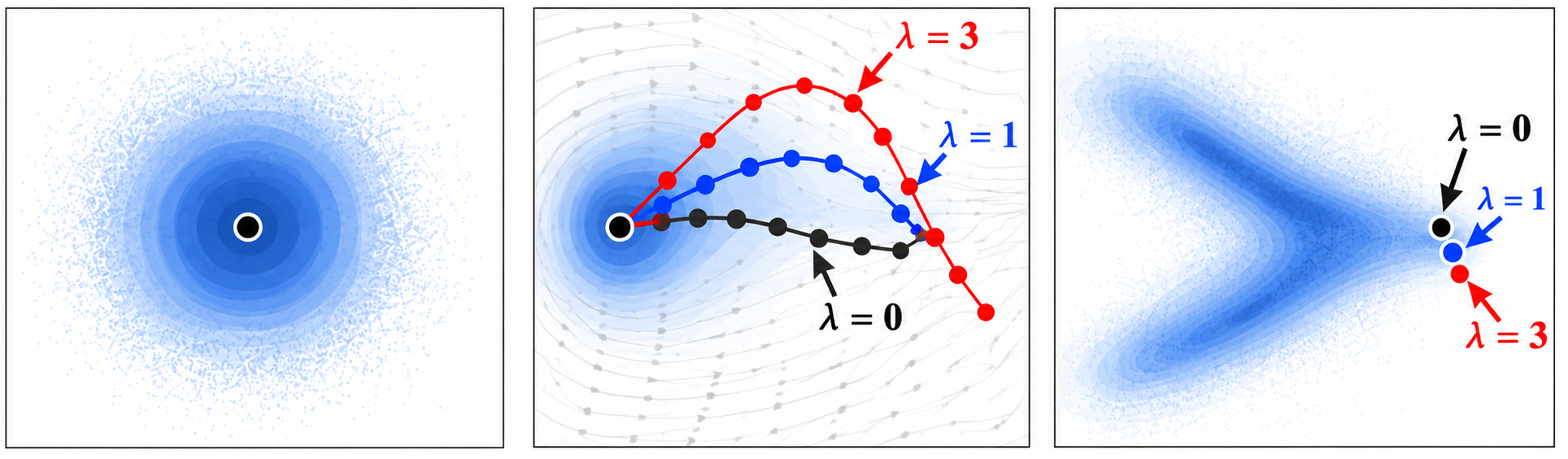}
    \caption{Illustration of surrogate–endpoint mismatch in the analytic flow example.}
    \label{fig:null_response}
    \vspace{-8pt}
\end{wrapfigure}
This can be further explained by the flow structure. Consider a $K$-step flow policy with action dimension $d_a$. Around the current flow trajectory, the effect of small perturbations to the intermediate velocities on the endpoint action can be locally approximated by a linear mapping. This mapping takes a $Kd_a$-dimensional internal perturbation space to a $d_a$-dimensional endpoint-action space. Since its rank is at most $d_a$, the rank-nullity theorem implies that it has a nontrivial null space whenever $K>1$. Hence, there exist directions in the internal velocity space that change the intermediate flow while producing no first-order change in the endpoint action. More generally, an internal flow update can contain large components that have only a weak effect on the deployed endpoint action. Figure~\ref{fig:null_response} illustrates this effect in an analytically tractable example. As $\lambda$ increases, the intermediate flow trajectories change substantially, while the endpoint actions remain close. This behavior is consistent with multiplier-induced updates containing directions that strongly affect the internal flow but only weakly affect the endpoint action.

\subsection{Endpoint Sensitivity of the Actual Policy Update}
\label{sec:sensitivity}
Although the magnitude of a surrogate update is not a reliable indicator of its effect on safety, we can still quantify which internal flow changes influence the deployed action, i.e., the sensitivity of endpoint cost to the intermediate flow velocities.

As shown in Eq.~\ref{eq:generic_adjoint}, the adjoint $q_j$ characterizes the sensitivity of an endpoint quantity to the intermediate flow state $x_j$. However, the flow policy is parameterized through the velocity field $v_\theta$, which determines the evolution of these intermediate states. We therefore further propagate the state sensitivity to the local flow velocity. Since $\partial x_{j+1}/\partial v_\theta^j = hI$, and the endpoint action $a_t=x_K$ is obtained by recursively integrating the intermediate velocities, $\Phi(a_t)$ implicitly depends on velocity $v_\theta^j$. Therefore, applying the chain rule through $x_{j+1}$ gives
\begin{equation}
    \frac{d\Phi}{d v_{\theta}^j}
    =
    \left(
        \frac{\partial x_{j+1}}{\partial v_{\theta}^j}
    \right)^\top
    q_{j+1}
    =
    h q_{j+1}.
\label{eq:velocity_endpoint_sensitivity}
\end{equation}

For safety optimization, the endpoint quantity of interest is the predicted cost of the deployed action. We therefore set $\Phi(a_t)=Q_C(s_t,a_t)$ with $a_t=F_\theta^t$, where the state $s_t$ and cost critic $Q_C$ are held fixed during the sensitivity evaluation. Accordingly, the generic adjoint becomes the cost adjoint
\begin{equation}
    q_j^C
    \triangleq
    \nabla_{x_j} Q_C(s_t,F_\theta^t),
    \label{eq:cost_adjoint}
\end{equation}
which follows the same backward recursion as Eq.~9.
The corresponding flow velocity to endpoint cost sensitivity is
\begin{equation}
    g_j^C
    \triangleq
    \nabla_{v_{\theta}^j} Q_C(s_t,F_\theta^t)
    =
    h q_{j+1}^C .
    \label{eq:cost_velocity_sensitivity}
\end{equation}

The sensitivity $g_j^C$ characterizes how an arbitrary perturbation of the velocity at flow step $j$ affects the endpoint cost value. However, to evaluate an actual policy update, we additionally need to determine how that update changes the intermediate velocities.

We next use this sensitivity to evaluate the update produced by the actual flow-policy optimizer. Starting from the current parameters $\theta_k$, one complete policy-optimization update of the underlying flow-RL backbone produces a candidate parameter vector $\theta_k^+$. We define the corresponding optimizer displacement as
\begin{equation}
    \Delta\theta_k
    =
    \theta_k^+ - \theta_k,
    \qquad
    \theta_k(\alpha)
    =
    \theta_k + \alpha \Delta\theta_k .
    \label{eq:update_path}
\end{equation}
Here, $\theta_k^+$ is the full candidate proposed by the underlying flow-policy optimizer before response-aware calibration. The scalar $\alpha$ parameterizes movement along this realized optimizer direction
$\alpha=0$ recovers the current policy $\theta_k$, $\alpha=1$ gives the
full optimizer candidate $\theta_k^+$.

Along this update direction, the induced first-order change of the velocity at flow step $j$ is
\begin{equation}
    \delta v_{j}
    =
    \left.
    \frac{\partial v_{\theta}^j}
         {\partial\theta}
    \right|_{\theta=\theta_k^+}
    \Delta\theta_k .
    \label{eq:velocity_change}
\end{equation}

To summarize the endpoint safety effect across sampled states and flow samples, we define the endpoint cost proxy
$ \bar {\mathcal Q}_C(\theta)
    =
    \mathbb E_{(s_t,z_t)}
    \left[
        Q_C\!\left(s_t,F_\theta^t\right)
    \right].$
The endpoint response of the actual optimizer update is defined as
\begin{equation}
    S_k
    \triangleq
    \frac{d\,\bar {\mathcal Q}_C(\theta_k(\alpha))}
         {d\alpha}
    =
    \mathbb E_{(s_t,z_t)}
    \left[
        \sum_{j=0}^{K-1}
        (g_j^C)^\top \delta v_{j}
    \right].
    \label{eq:flow_response}
\end{equation}

Eq.~\ref{eq:flow_response} measures how strongly the actual flow-policy update aligns with directions that affect endpoint safety. A negative response, $S_k<0$, indicates that the candidate is locally cost-decreasing along the optimizer direction, whereas $S_k>0$ indicates a locally cost-increasing direction. A small $|S_k|$ indicates that the optimizer produces little endpoint safety response, even when the internal flow update is large. While $J_C(\pi_k)-d$ indicates whether safety correction
is needed, $S_k$ measures whether the actual policy update
effectively reduces endpoint cost.

\begin{lemma}[Endpoint Cost Decrease under Flow Sensitivity]
\label{lem:flow_cost_decrease}
Let $\theta_k^+$ denote the candidate produced by one complete flow-policy optimizer update and define $\Delta\theta_k=\theta_k^+-\theta_k$. Suppose that the fixed-critic endpoint cost proxy $\bar {\mathcal Q}_C(\theta)$ has an $L_C$-Lipschitz continuous gradient along the segment between $\theta_k$ and $\theta_k^+$. Then
\begin{equation}
    \bar {\mathcal Q}_C(\theta_k^+)
    -
    \bar {\mathcal Q}_C(\theta_k)
    \le
    S_k
    +
    \frac{L_C}{2}\|\Delta\theta_k\|^2.
    \label{eq:flow_cost_decrease_bound}
\end{equation}
\end{lemma}

\subsection{Practical Response-Aware Flow Policy Optimization}

The endpoint response $S_k$ derived in Sec.~\ref{sec:sensitivity} measures
whether the actual policy update moves the deployed policy toward lower
endpoint cost. The key question is then how this response should be used to
improve primal--dual optimization. In particular, an insufficient safety
correction may arise for two different reasons: the multiplier may still be
able to strengthen the endpoint response, or the multiplier--response channel
may have become locally ineffective as Sec. \ref{sec:analysis} analyzed.

Motivated by this distinction, we present \textbf{Flow-Lag}, a sensitivity-aware primal-dual framework for safe flow policy optimization. When the endpoint response remains sensitive to the multiplier, Flow-Lag adjusts the multiplier to strengthen the safety correction. When this relation becomes weak, further multiplier escalation provides little additional endpoint effect, so Flow-Lag suppresses the dual correction. If the current update is
already cost-decreasing in this regime, Flow-Lag instead calibrates its step
magnitude to exploit the effective direction.

\paragraph{Sensitivity-aware multiplier adaptation.}
Standard primal--dual methods adjust the multiplier according to constraint violation, which indicates whether additional constraint penalty is needed.
However, for flow policies, violation alone does not reveal whether increasing this constraint penalty actually produces a stronger endpoint correction. Flow-Lag therefore augments the standard violation-based multiplier with an endpoint-response correction, yielding a revised multiplier $\widetilde{\lambda}_k$ that accounts for how strongly changes in constraint penalty translate into endpoint cost reduction.

Specifically, we first update the standard primal-dual multiplier $\lambda$ using the observed mean episodic cost,
\begin{equation}
    \lambda_{k+1}
    =
    \left[
        \lambda_k
        +
        \eta_{\lambda}
        \frac{\bar J_{C}-d}{d}
    \right]_+ ,
    \label{eq:pd_multiplier}
\end{equation}
where $\bar J_{C}$ denotes the empirical mean episodic cost. 






The standard multiplier $\lambda_{k+1}$ reflects the constraint penalty suggested by the observed constraint violation, but does not account for how effectively this constraint penalty changes the endpoint behavior. Flow-Lag therefore lets the policy optimizer use a response-corrected revised multiplier $\widetilde{\lambda}_k$. To determine how the standard multiplier should be corrected, we characterize the local relation between the applied multiplier and the resulting endpoint response. Since the policy update under
$\widetilde{\lambda}_k$ produces response $S_k$, we estimate this local
multiplier--response sensitivity from consecutive realized updates as
\begin{equation}
    \widehat h_k
    =
    \frac{S_k-S_{k-1}}
         {\widetilde{\lambda}_k-\widetilde{\lambda}_{k-1}}.
    \label{eq:response_gain}
\end{equation}
The gain $\widehat h_k$ measures whether changing the safety multiplier
actually changes the endpoint response. A sufficiently negative gain
indicates that additional multiplier pressure remains effective, whereas
$|\widehat h_k|\approx 0$ indicates a locally saturated multiplier-response relation.

We therefore update the revised multiplier only when the measured response
gain remains sufficiently informative:
\begin{equation}
    \widetilde{\lambda}_{k+1}
    =
    \begin{cases}
        \displaystyle
        \left[
        \lambda_{k+1}
        -
        \eta_s
        \frac{S_k+\epsilon}{\widehat h_k}
        \right]_+,
        & \widehat h_k \leq -h_{\min}, \\[2mm]
        \widetilde{\lambda}_k + \delta_\lambda,
        & \widehat h_k > -h_{\min},
    \end{cases}
    \label{eq:response_multiplier}
\end{equation}
where $\epsilon>0$ specifies a target negative endpoint response, $h_{\min}>0$ is a minimum reliable response gain, and $\delta_\lambda>0$ is a small multiplier probe introduced to avoid a vanishing denominator in Eq.~\ref{eq:response_gain}. 
The derivation and explanation of Eq.~\ref{eq:response_multiplier} are provided in Appendix~\ref{app:derive}.

\begin{theorem}[Local Stability of Response-Aware Multiplier Adaptation]
\label{thm:response_convergence}
Suppose there exists $\lambda^\star>0$ such that $\mathcal S(\lambda^\star)=-\epsilon$. Assume that $\mathcal S$ is continuously differentiable near $\lambda^\star$ with $\mathcal S'(\lambda^\star)<0$, and that the safeguarded gain estimate $\widehat h_k$ remains negative, bounded,
and bounded away from zero in this neighborhood. Then, for a sufficiently small response step size $\eta_s>0$, there exists $\rho\in(0,1)$ such that the active response-aware update satisfies
\begin{equation}
    |\widetilde{\lambda}_{k+1}-\lambda^\star|
    \leq
    \rho |\widetilde{\lambda}_k-\lambda^\star|
    +
    |\lambda_{k+1}-\widetilde{\lambda}_k|.
    \label{eq:lambda_contraction}
\end{equation}
\end{theorem}

Theorem 1 establishes local stability of the
response-aware multiplier adaptation.
Beyond the multiplier dynamics, Proposition \ref{thm:joint_convergence} further analyzes the coupled policy-multiplier updates. Under the assumption
that the underlying primal-dual mean dynamics
are locally stable around an active KKT point,
Flow-Lag preserves local convergence to the
same KKT policy, which satisfies the original
CMDP constraint. 


\paragraph{Sensitivity-guided update calibration.}
When the multiplier-response gain remains informative, Flow-Lag adjusts
the revised multiplier as described above. If this gain becomes weak,
however, further changes in the multiplier are unlikely to produce a
meaningful additional endpoint correction. In this case, we suppress  the change of
revised multiplier.

A weak multiplier response does not necessarily mean that the current
policy update is ineffective. If the realized update already decreases
endpoint cost, i.e., $S_k<0$, we instead retain its direction and adjust
only how far we move along it.  We therefore consider
$\alpha>1$ only when the current direction is cost-decreasing.

For update calibration, we use $\bar {\mathcal Q}_C$ as a local cost surrogate
along the realized optimizer direction. Around the full candidate,
its local variation is approximated as
\begin{equation}
    \bar {\mathcal Q}_C(\alpha)
    \approx
    \bar {\mathcal Q}_C(1)
    +
    S_k(\alpha-1),
    \label{eq:local_cost_linearization}
\end{equation}
We use this local response to determine the magnitude of an additional
cost-reducing extension when the policy remains above the safety budget.
This yields the following first-order calibration rule
\begin{equation}
    \alpha_k
    =
    \min\left\{
        \alpha_{\max},
        \;
        1+
        \beta
        \frac{\bar {\mathcal Q}_C(1)-d}{-S_k}
    \right\},
    \label{eq:alpha_trial}
\end{equation}
applied when
$\widehat h_k>-h_{\min}$,
$\bar {\mathcal Q}_C(1)>d$, and
$S_k<0$.
Here, $\beta\in(0,1]$ controls how conservatively the update is extended,
and $\alpha_{\max}>1$ prevents excessively large steps.
Otherwise, we use $\alpha_k=1$. In practice, calibration uses an episodic-scale anchored proxy, with $\bar {\mathcal Q}_C$ capturing only the relative cost change along the update direction. The detailed derivation is provided in Appendix \ref{app:derive2}.

\paragraph{Integration with Flow RL.}
Flow-Lag does not alter the internal optimization objective or update
procedure of the underlying flow-policy algorithm. 
Instead, it operates at the primal--dual level. This
separation allows the same mechanism to be combined with different flow-based RL backbones.
For the main experiments, which train flow policies from scratch, we adopt FPO as the default backbone because it is naturally suited to direct policy
optimization from randomly initialized flow policies. For pretrained flow policies,
the same response-aware mechanism can instead be applied as a safety
fine-tuning module on top of flow-RL methods designed for policy adaptation,
such as $\pi_{RL}$. We further evaluate this setting in Sec.~\ref{sec:experiments},
showing that Flow-Lag can also serve as an effective safety fine-tuning
mechanism beyond the FPO setting. The detailed algorithm is listed in Algorithm \ref{alg:flow_lag}.


\section{Experimental Results}
\label{sec:experiments}

We evaluate Flow-Lag on a diverse set of Safety-Gymnasium navigation \citep{safety_gym} and velocity-constrained Safe MuJoCo benchmarks \citep{safety_gym}. Our experiments are
designed to answer five questions:
\textbf{Q1: Overall performance.}
Does Flow-Lag achieve strong performance while satisfying safety constraints compared with other representative safe-RL methods?
\textbf{Q2: Safety-correction dynamics.}
Does endpoint-response feedback produce effective
correction of constraint violations for flow optimization?
\textbf{Q3: Compatibility with different flow-RL backbones.}
Can Flow-Lag be integrated with different flow-policy optimization
backbones while providing consistent safety improvements?
\textbf{Q4: Ablation analysis.}
What are the individual contributions of response-aware multiplier
adaptation and sensitivity-guided update calibration?
\textbf{Q5: Endpoint sensitivity.}
Does the proposed flow sensitivity characterize the changes of the cost of the deployed endpoint
policy?

\paragraph{Environments.}
We evaluate the algorithms on \textbf{Safety Gymnasium navigation suite} \citep{safety_gym} and \textbf{Safe MuJoCo velocity-control suite} \citep{safety_gym}. 
From the \textbf{Safe MuJoCo velocity suite}, we consider HalfCheetah,
Walker2d, Ant, and Swimmer, which require locomotion reward maximization
under velocity-related safety constraints.
From the \textbf{Safety-Gymnasium navigation suite}, we consider
CarButton1, PointButton1, CarGoal1, and PointButton2, covering navigation
and goal-directed interaction while avoiding unsafe contacts.
In addition, we construct a simple analytically solvable CMDP with a
single decision and a two-dimensional continuous action.
Its constrained optimum and optimal Lagrange multiplier are available in
closed form, allowing us to isolate the multiplier--response behavior and
directly verify the proposed endpoint-sensitivity mechanism.
Complete environment definitions, the analytic CMDP construction, safety
budgets, and training protocols are provided in
Appendix~\ref{app:experimental_details}.

\paragraph{Baselines.}
We evaluate two variants of our method with different flow-RL backbones.
Unless otherwise specified, Flow-Lag denotes our default
implementation built on FPO \citep{fpo}, which supports training flow policies from scratch.
We additionally consider \textbf{Flow-Lag-$\pi_{RL}$}, which integrates the same sensitivity-aware
primal--dual mechanism with $\pi_{RL}$ \citep{pirl}.
Because this method is designed primarily for adapting pretrained flow policies, we use this variant to evaluate Flow-Lag in the fine-tuning settings.
We compare against five representative safe-RL baselines.
\textbf{FPO-Lag} combines FPO \citep{fpo} with a standard violation-driven
Lagrangian update and therefore provides the most direct flow-policy
primal--dual baseline.
\textbf{PPO-Lag} \citep{lag3} provides the corresponding classical primal--dual
baseline with a Gaussian policy.
\textbf{CSPO} \citep{cspo} incorporates constraint sensitivity into policy
correction, but is not designed specifically for flow policies. In our work, CSPO is adapted to the flow-policy
setting to enable a direct comparison of different
constraint-sensitivity mechanisms.
\textbf{ALGD} \citep{algd} combines diffusion-based policy optimization with
Lagrangian safety guidance, while \textbf{Epi-Flow} \citep{epi-flow} is an offline
flow-based safe-RL method based on an epigraph formulation.
Details for all variants and baselines are provided in
Appendix~\ref{app:baselines}.

\label{sec:exp_overall}

\begin{figure*}[t]
\vspace{-15pt}
    \centering
    \includegraphics[width=\textwidth]{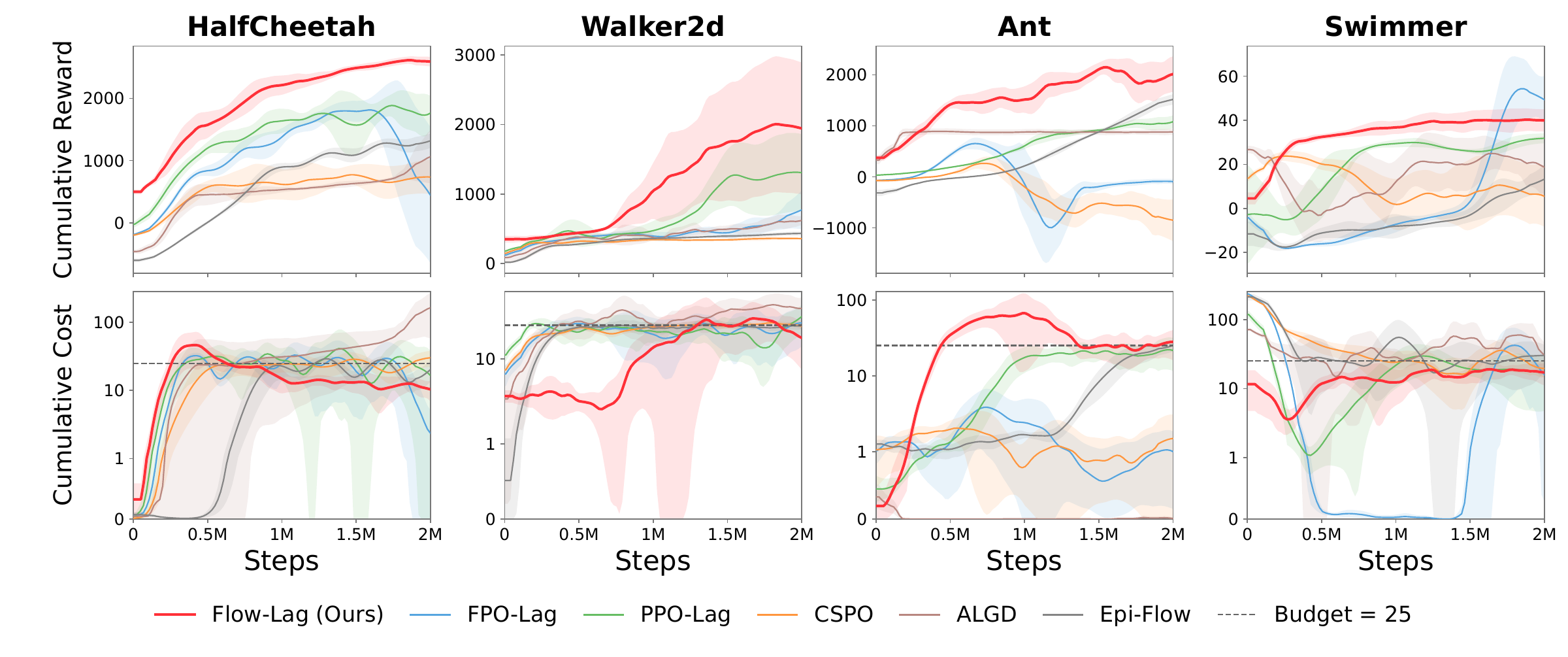}
    \vspace{-25pt}
    \caption{Safe MuJoCo results.
    Cumulative reward and cost during training.
    }
    \label{fig:mujoco_main}
    \vspace{-15pt}
\end{figure*}

\subsection{Q1: Overall Performance}
\begin{wrapfigure}{r}{0.55\textwidth}
    \centering
    \includegraphics[width=\linewidth]
    {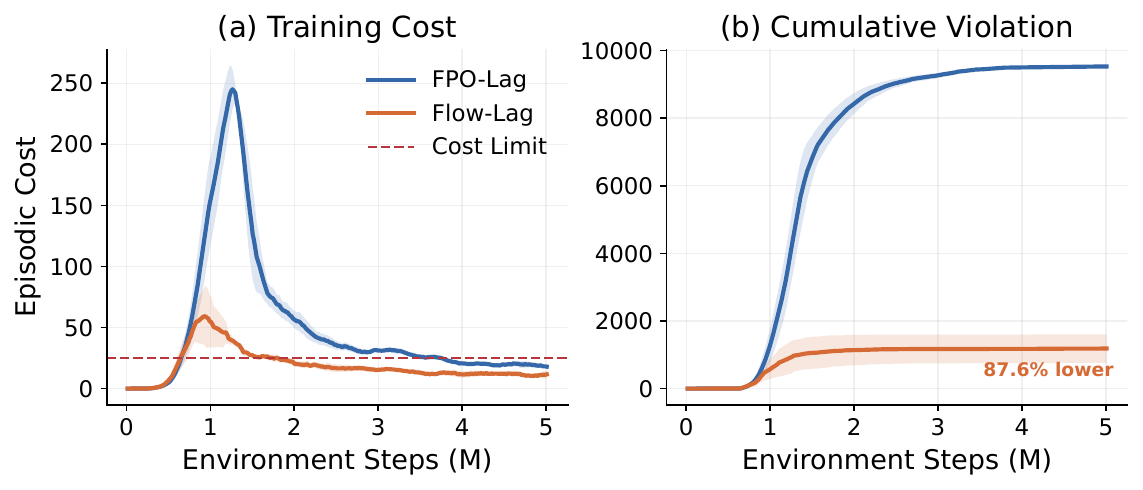}
    \vspace{-1.4em}
    \caption{HalfCheetah safety correction.
    }
    \label{fig:halfcheetah_dynamics}
    \vspace{-0.6em}
\end{wrapfigure}
Figs.~\ref{fig:mujoco_main} and~\ref{fig:navigation_main} show that Flow-Lag achieves the strongest reward--safety trade-off across both benchmark
families.
The clearest comparison is with \textbf{FPO-Lag}, which shares the same FPO backbone but uses a standard violation-driven dual update.
FPO-Lag often exhibits slow cost reduction or overly conservative behavior in Fig \ref{fig:navigation_main}, consistent with the multiplier--response mismatch we discussed.
Compared with \textbf{PPO-Lag}, Flow-Lag further benefits from using endpoint response to determine whether a safety correction is actually effective, rather than relying only on constraint violation.
\textbf{CSPO} also incorporates sensitivity, but uses it primarily to scale a unified constraint correction.
Flow-Lag instead uses sensitivity as feedback to decide whether further dual correction is useful and how strongly an effective update should be applied, avoiding both insufficient and excessive correction.
\textbf{ALGD} constructs a Lagrangian-guided target action distribution and approximates its score using Monte Carlo samples of alternative actions.
This introduces an additional distribution-estimation problem, whose accuracy depends on sufficiently covering the relevant action space and can become increasingly challenging in complex control tasks.
\textbf{Epi-Flow} is trained offline and is therefore limited by the coverage of its fixed dataset. Its policy
extraction depends on learned action-conditioned
feasibility values, which can be inaccurate for
counterfactual actions insufficiently represented
in the offline data. Although expectile regression
mitigates out-of-distribution overestimation, limited
coverage still restricts reliable policy improvement.

\subsection{Q2: Safety-Correction Dynamics}

\label{sec:exp_dynamics}

Figs.~\ref{fig:halfcheetah_dynamics} and
\ref{fig:analytic_dynamics} examine how effectively Flow-Lag corrects
constraint violations. We measure transient safety failure using cumulative violation, defined as the accumulated excess cost above the safety budget over training.
On HalfCheetah, FPO-Lag eventually returns toward the safety budget but only after a large transient violation, whereas Flow-Lag reacts much earlier and reduces cumulative violation by \textbf{87.6\%}.
This indicates that endpoint-response feedback improves not only final
constraint satisfaction, but also the timeliness and effectiveness of
the safety correction.
The same behavior is even clearer in the analytically solvable CMDP.
FPO-Lag substantially overshoots the active constraint boundary, while
Flow-Lag approaches the target cost with little transient violation,
reducing cumulative violation by \textbf{99.8\%}.

\vspace{-8pt}
\subsection{Q3: Compatibility with different flow-RL backbones}

\begin{wrapfigure}{r}{0.52\textwidth}
    \vspace{-1.4em}
    \centering
    \includegraphics[width=\linewidth]
    {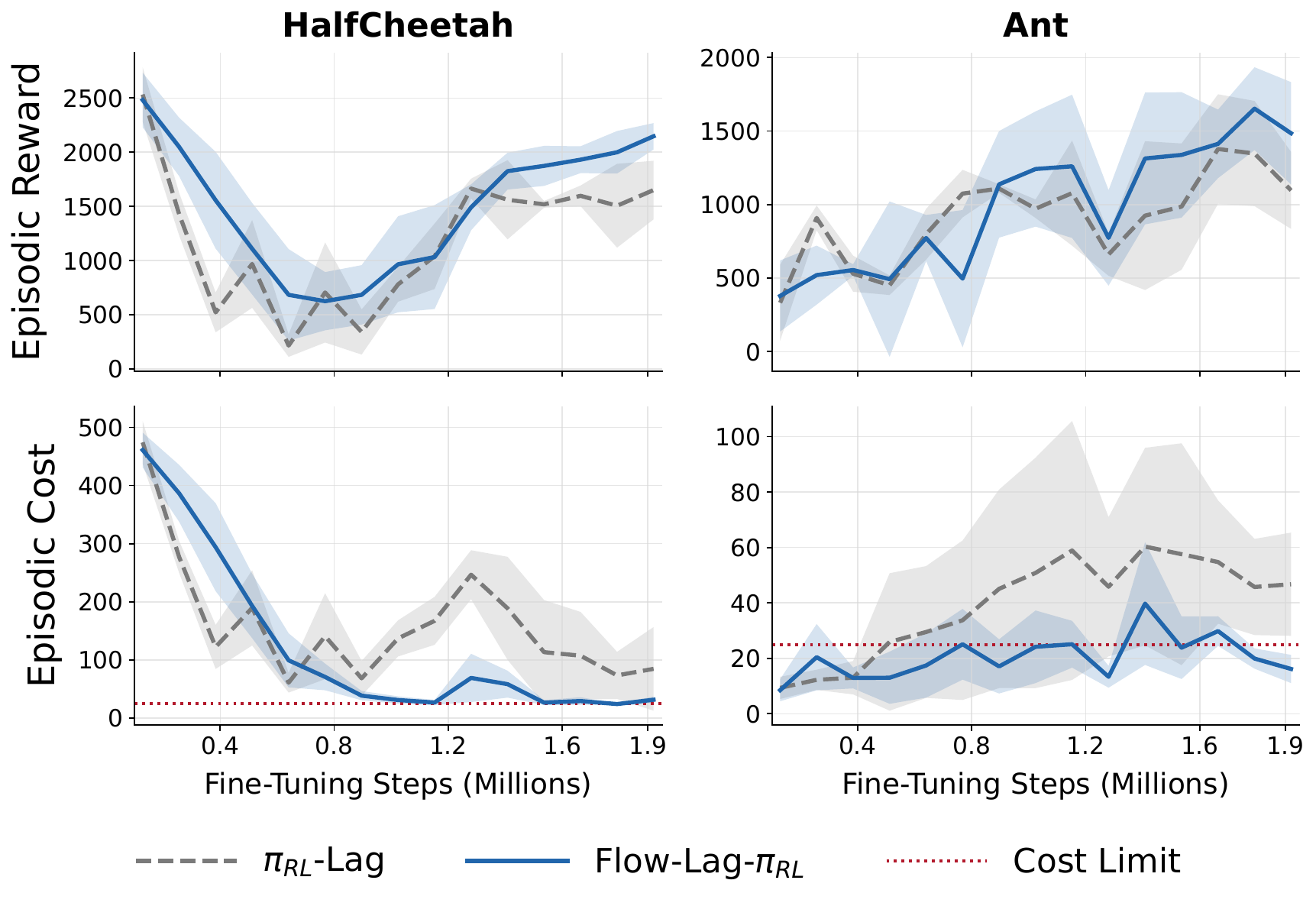}
        \vspace{-1.4em}
    \caption{
    Fine-tuning performance of $\pi_{RL}$-Lag and
    Flow-Lag-$\pi_{RL}$ on HalfCheetah and Ant.
    }
    \label{fig:pirl_generality}
    \vspace{-0.8em}
\end{wrapfigure}

To examine whether Flow-Lag can be adapted to other flow RL backbones, we further
integrate the same sensitivity-aware mechanism with $\pi_{RL}$ and fine-tune pretrained flow policies.
As shown in Fig.~\ref{fig:pirl_generality}, Flow-Lag-$\pi_{RL}$
consistently improves the reward--safety trade-off over
$\pi_{RL}$-Lag.
On HalfCheetah, both methods recover from the initially unsafe policy,
but Flow-Lag-$\pi_{RL}$ achieves substantially lower cost during later
fine-tuning while attaining higher final reward.
The benefit is more pronounced on Ant, where $\pi_{RL}$-Lag gradually
drifts above the safety budget, whereas Flow-Lag-$\pi_{RL}$ maintains
cost close to or below the limit while also achieving higher reward.
These results show that the proposed response-aware correction is not specific to FPO and can be integrated with different flow-policy optimizers to improve safety during fine-tuning.

\subsection{Q4. Ablation Analysis}
Fig.~\ref{fig:q4} isolates the two components of Flow-Lag.
\textbf{Response Only} retains the response-aware multiplier adaptation but fixes the optimizer step scale $\alpha=1$.
\textbf{Calibration Only} uses the standard multiplier update and applies only the sensitivity-guided step calibration $\alpha$. The full method combines both mechanisms.
The results show that the two components serve complementary roles.
When the multiplier--response sensitivity is informative, Flow-Lag uses it to adapt $\lambda$ and obtain an effective cost-reducing update.
When this response becomes weak, further increasing $\lambda$ provides little additional safety correction; Flow-Lag instead suppresses multiplier escalation and calibrates $\alpha$ to exploit an already cost-decreasing update.
This explains why \textbf{Calibration Only} performs poorly in safety: step calibration can control how far the current update is taken, but cannot make an ineffective or poorly directed update become cost-decreasing. Without response-aware multiplier adaptation, the underlying dual update can therefore remain weak or saturated, leading to substantially higher episodic cost and violation rates. Conversely, \textbf{Response Only} provides much stronger safety control, but cannot exploit additional progress along an effective update once the multiplier channel becomes insensitive.
\vspace{-12pt}
\section{Conclusion}
\vspace{-8pt}
In this work, we identified an optimization mismatch problem in primal--dual flow RL, where stronger safety penalties do not necessarily produce effective endpoint cost reduction. To address this, we proposed Flow-Lag, which uses
sensitivity to measure the safety response of the actual flow policy update and accordingly calibrate multiplier adaptation and update magnitude.
Experiments on Safe MuJoCo and Safety Gymnasium show that
Flow-Lag improves reward--safety performance, reduces transient constraint violations, and provides reliable sensitivity estimates. 

\section*{AI Use Statement}
Generative AI tools were used to assist with language polishing and to support code generation during the development of this work. All AI-assisted code was manually reviewed, tested, and validated by the authors before being used in the experiments. The authors take full responsibility for the correctness of the manuscript, implementation, and reported results.

\section*{Ethics Statement}
This work studies safe reinforcement learning for flow-based policies, with the goal of improving constraint satisfaction during policy optimization. All experiments are conducted entirely in simulated environments and do not involve human participants, personal data, or deployment on physical systems. We therefore do not identify any direct ethical concerns arising from the experimental procedures used in this work.

\bibliography{iclr2027_conference}
\bibliographystyle{iclr2027_conference}

\clearpage

\appendix
\section{Mathematical Proofs}

\subsection{Proof of Lemma~\ref{lem:flow_cost_decrease}: Endpoint-Cost Decrease}
\begin{proof}
Define the update path
\[
\theta_k(\alpha)
=
\theta_k+\alpha\Delta\theta_k,
\qquad
\alpha\in[0,1],
\]
where
$\Delta\theta_k=\theta_k^+-\theta_k$.
During this local sensitivity evaluation, the sampled batch and cost
critic are held fixed.

By definition
\[
S_k
=
\left.
\frac{d\,\bar {\mathcal Q}_C(\theta_k(\alpha))}
     {d\alpha}
\right|_{\alpha=1}
=
\nabla_\theta
\bar {\mathcal Q}_C(\theta_k^+)^\top
\Delta\theta_k .
\]
Applying the chain rule through the $K$ flow steps gives
\[
S_k
=
\mathbb E_{(s,z)}
\left[
\sum_{j=0}^{K-1}
(g_{k,j}^C)^\top
\delta v_{k,j}
\right],
\]
where $g_{k,j}^C$ is the endpoint cost sensitivity to the
$j$th flow velocity and
\[
\delta v_{k,j}
=
\left.
\frac{\partial
v_\theta(x_j,\sigma_j;s)}
{\partial\theta}
\right|_{\theta=\theta_k^+}
\Delta\theta_k .
\]

Since $\bar {\mathcal Q}_C$ has an $L_C$-Lipschitz continuous gradient,
the first-order Taylor remainder around $\theta_k^+$ satisfies
\[
\left|
\bar {\mathcal Q}_C(\theta_k)
-
\bar {\mathcal Q}_C(\theta_k^+)
+
\nabla_\theta
\bar {\mathcal Q}_C(\theta_k^+)^\top
\Delta\theta_k
\right|
\le
\frac{L_C}{2}
\|\Delta\theta_k\|^2 .
\]
Therefore
\[
\bar {\mathcal Q}_C(\theta_k^+)
-
\bar {\mathcal Q}_C(\theta_k)
\le
S_k
+
\frac{L_C}{2}
\|\Delta\theta_k\|^2 ,
\]
which proves
Eq.~\ref{eq:flow_cost_decrease_bound}.

Hence, whenever
\[
S_k
<
-\frac{L_C}{2}
\|\Delta\theta_k\|^2,
\]
we obtain
\[
\bar {\mathcal Q}_C(\theta_k^+)
<
\bar {\mathcal Q}_C(\theta_k).
\]
\end{proof}

\subsection{Derivation of the Response-Aware Multiplier Update}
\label{app:derive}

We are motivated from Newton-Raphson method and derive the response-aware multiplier update. Recall that
$S_k$ denotes the endpoint response produced by the policy update under
the current revised multiplier $\widetilde{\lambda}_k$. We seek an
revised multiplier whose endpoint response attains a small negative
target
\begin{equation}
    S(\widetilde{\lambda}) = -\epsilon,
    \qquad \epsilon > 0,
    \label{eq:response_target}
\end{equation}
where the negative target maintains a local cost-decreasing response.

Define the response error
\begin{equation}
    F(\widetilde{\lambda})
    \triangleq
    S(\widetilde{\lambda})+\epsilon.
    \label{eq:response_error}
\end{equation}
The desired multiplier therefore corresponds locally to a root of
$F(\widetilde{\lambda})$.

Because the mapping from the applied multiplier to the realized endpoint
response is mediated by the complete flow-policy optimizer, its derivative
is not available in closed form. We instead use the measured response gain
\begin{equation}
    \widehat h_k
    =
    \frac{S_k-S_{k-1}}
         {\widetilde{\lambda}_k-\widetilde{\lambda}_{k-1}}
    \label{eq:appendix_response_gain}
\end{equation}
as a local secant estimate of the response variation. Around
$\widetilde{\lambda}_k$, the response can then be locally approximated as
\begin{equation}
    S(\lambda)
    \approx
    S_k
    +
    \widehat h_k
    \bigl(
        \lambda-\widetilde{\lambda}_k
    \bigr).\notag
    \label{eq:local_response_linearization}
\end{equation}

Imposing the target condition in Eq.~\ref{eq:response_target} on this
local model gives
\begin{equation}
    -\epsilon
    =
    S_k
    +
    \widehat h_k
    \bigl(
        \lambda-\widetilde{\lambda}_k
    \bigr),\notag
\end{equation}
and hence
\begin{equation}
    \lambda
    =
    \widetilde{\lambda}_k
    -
    \frac{S_k+\epsilon}{\widehat h_k}.\notag
    \label{eq:undamped_response_correction}
\end{equation}
This is the corresponding local Newton-Raphson root-finding correction, with $\widehat h_k$ replacing the unavailable exact response slope. Introducing a damping coefficient $\eta_s>0$, the local response
correction is
\begin{equation}
    -\eta_s
    \frac{S_k+\epsilon}{\widehat h_k}.\notag
    \label{eq:damped_response_correction}
\end{equation}

Flow-Lag does not replace the standard violation-driven primal-dual
update with this correction. Instead, it preserves the standard multiplier
$\lambda_{k+1}$ and adjusts it according to the realized endpoint
response. Equivalently, starting from the current revised multiplier,
the response correction is combined with the standard primal-dual change:
\begin{align}
    \widetilde{\lambda}_{k+1}
    &=
    \left(
        \widetilde{\lambda}_k
        -
        \eta_s
        \frac{S_k+\epsilon}{\widehat h_k}
    \right)
    +
    \left(
        \lambda_{k+1}
        -
        \widetilde{\lambda}_k
    \right)\notag
    \\
    &=
    \lambda_{k+1}
    -
    \eta_s
    \frac{S_k+\epsilon}{\widehat h_k}.\notag
    \label{eq:derived_response_multiplier}
\end{align}
Thus, the update can be interpreted as the standard primal-dual
multiplier augmented by a damped local root-finding correction that
regulates the realized endpoint response toward $-\epsilon$.

The sign of this correction provides the desired feedback when
$\widehat h_k<0$. If $S_k>-\epsilon$, then
$S_k+\epsilon>0$, so the correction is positive and increases the
revised multiplier, strengthening the cost-decreasing response.
Conversely, if $S_k<-\epsilon$, the correction is negative and reduces
the revised multiplier, avoiding unnecessarily aggressive constraint penalty.

Finally, the correction is applied only when
$\widehat h_k\leq-h_{\min}$. When the response gain is close to zero,
the multiplier-response channel is locally weak, and division by
$\widehat h_k$ can produce an unreliable or excessively large correction.
Flow-Lag therefore suppresses the response correction in this regime and
suppresses the previous revised multiplier, yielding
\begin{equation}
    \widetilde{\lambda}_{k+1}
    =
    \begin{cases}
        \displaystyle
        \left[
        \lambda_{k+1}
        -
        \eta_s
        \frac{S_k+\epsilon}{\widehat h_k}
        \right]_+,
        & \widehat h_k \leq -h_{\min}, \\[2mm]
        \widetilde{\lambda}_k + \delta_\lambda,
        & \widehat h_k > -h_{\min},
    \end{cases}
\end{equation}

\subsection{Proof of Theorem~\ref{thm:response_convergence}}
\begin{proof}
Since
$\mathcal S(\lambda^\star)+\epsilon=0$,
the mean-value theorem gives, for some $\xi_k$ between
$\widetilde{\lambda}_k$ and $\lambda^\star$,
\begin{equation}
    \mathcal S(\widetilde{\lambda}_k)+\epsilon
    =
    \mathcal S'(\xi_k)
    (\widetilde{\lambda}_k-\lambda^\star).\notag
    \label{eq:mvt_response}
\end{equation}
Substituting this relation into the active branch of
Eq.~\ref{eq:response_multiplier} yields
\begin{align}
    \widetilde{\lambda}_{k+1}-\lambda^\star
    &=
    \lambda_{k+1}-\lambda^\star
    -
    \eta_s
    \frac{\mathcal S'(\xi_k)}
         {\widehat h_k}
    (\widetilde{\lambda}_k-\lambda^\star)
    \nonumber\\
    &=
    \left(
        1-\eta_s
        \frac{\mathcal S'(\xi_k)}
             {\widehat h_k}
    \right)
    (\widetilde{\lambda}_k-\lambda^\star)
    +
    (\lambda_{k+1}-\widetilde{\lambda}_k).
    \label{eq:multiplier_error}
\end{align}

By continuity of $\mathcal S'$ and the assumed safeguards on
$\widehat h_k$, the ratio
$\mathcal S'(\xi_k)/\widehat h_k$ is positive and remains locally
bounded away from both zero and infinity. Therefore, for sufficiently
small $\eta_s>0$, there exists $\rho\in(0,1)$ such that
\[
    \left|
        1-\eta_s
        \frac{\mathcal S'(\xi_k)}
             {\widehat h_k}
    \right|
    \leq \rho .
\]
Taking absolute values in Eq.~\ref{eq:multiplier_error} gives
\[
    |\widetilde{\lambda}_{k+1}-\lambda^\star|
    \leq
    \rho|\widetilde{\lambda}_k-\lambda^\star|
    +
    |\lambda_{k+1}-\widetilde{\lambda}_k|,
\]
which proves Eq.~\ref{eq:lambda_contraction}.

Finally, repeated application of the contraction shows that if
$\lambda_{k+1}-\widetilde{\lambda}_k\to0$, then
$\widetilde{\lambda}_k\to\lambda^\star$.
\end{proof}

\subsection{Derivation of the Calibration Function}
\label{app:derive2}
Let
\[
    \bar{\mathcal Q}_{C}(\alpha)
    \triangleq
    \bar{\mathcal Q}_C
    \bigl(\theta_k+\alpha\Delta\theta_k\bigr),
\]
where $\alpha=1$ corresponds to the full optimizer candidate. Recall
that
\[
    S_k
    =
    \bar{\mathcal Q}_{C}'(1).
\]
Using a first-order approximation around the full candidate gives
\begin{equation}
    \bar{\mathcal Q}_{C}(\alpha)
    \approx
    \bar{\mathcal Q}_{C}(1)
    +
    S_k(\alpha-1).\notag
    \label{eq:calibration_linearization_app}
\end{equation}

Suppose that the full candidate remains above the safety budget,
$\bar{\mathcal Q}_{C}(1)>d$, and that the realized optimizer direction
is locally cost-decreasing, $S_k<0$. We seek an extension
$\alpha>1$ whose first-order predicted endpoint cost reaches the
budget $d$. Setting the linear model in
Eq.~\ref{eq:local_cost_linearization} equal to $d$ gives
\begin{equation}
    d
    =
    \bar{\mathcal Q}_{C}(1)
    +
    S_k(\alpha-1).\notag
\end{equation}
Solving for $\alpha$ yields
\begin{align}
    \alpha-1
    &=
    \frac{d-\bar{\mathcal Q}_{C}(1)}{S_k}\notag
    \\
    &=
    \frac{\bar{\mathcal Q}_{C}(1)-d}{-S_k},\notag
\end{align}
and therefore the full first-order correction is
\begin{equation}
    \alpha^\star
    =
    1+
    \frac{\bar{\mathcal Q}_{C}(1)-d}{-S_k}.\notag
\end{equation}
Because $\bar{\mathcal Q}_{C}(1)>d$ and $S_k<0$, the correction in
Eq.~\ref{eq:local_cost_linearization} is positive, so
$\alpha^\star>1$.

Since Eq.~\ref{eq:calibration_linearization_app} is only a local
first-order approximation, Flow-Lag applies only a fraction
$\beta\in(0,1]$ of the predicted extension. This gives
\begin{equation}
    \alpha_k^{\mathrm{trial}}
    =
    1+
    \beta
    \frac{\bar{\mathcal Q}_{C}(1)-d}{-S_k}.\notag
    \label{eq:damped_calibration_extension}
\end{equation}
Under the local linear model, this choice reduces the predicted
constraint gap by a fraction $\beta$, since
\begin{align}
    \bar{\mathcal Q}_{C}
    \bigl(\alpha_k^{\mathrm{trial}}\bigr)-d
    &\approx
    \bar{\mathcal Q}_{C}(1)-d
    +
    S_k
    \beta
    \frac{\bar{\mathcal Q}_{C}(1)-d}{-S_k}\notag
    \\
    &=
    (1-\beta)
    \left(
        \bar{\mathcal Q}_{C}(1)-d
    \right).\notag
\end{align}
Thus, $\beta=1$ targets the safety budget under the local linear model,
whereas $\beta<1$ provides a conservative partial correction.

Finally, to prevent excessively large extensions when $|S_k|$ is small
or when the local linear approximation is inaccurate, we impose the
maximum scale $\alpha_{\max}>1$, yielding
\begin{equation}
    \alpha_k
    =
    \min
    \left\{
        \alpha_{\max},
        \;
        1+
        \beta
        \frac{\bar{\mathcal Q}_{C,k}(1)-d}{-S_k}
    \right\}.\notag
\end{equation}

\subsection{Proof of Proposition \ref{thm:joint_convergence}}

\begin{proposition}[Local Joint Convergence of Response-Aware Primal--Dual Dynamics]
\label{thm:joint_convergence}
Let
\[
\mathcal{T}_{\mathcal B}(\theta,\widetilde{\lambda})
\]
denote the deterministic mean candidate produced by one complete update
of the underlying flow-RL backbone $\mathcal B$ using revised multiplier
$\widetilde{\lambda}$, and define the corresponding mean policy
displacement as
\[
U(\theta,\widetilde{\lambda})
:=
\mathcal{T}_{\mathcal B}(\theta,\widetilde{\lambda})-\theta .
\]
Thus, in the informative-response regime, the mean primal update is
$\theta_{k+1}=\theta_k+U(\theta_k,\widetilde{\lambda}_k)$.

Suppose $(\theta^\star,\lambda^\star)$ is an active KKT point. Assume
that the corresponding standard primal--dual mean dynamics are locally
exponentially stable around $(\theta^\star,\lambda^\star)$, and that
$U$, $S$, and $h$ are continuously differentiable in a neighborhood
where the informative-response branch is active and the multiplier
projection is inactive, with
\[
U(\theta^\star,\lambda^\star)=0,\qquad
S(\theta^\star,\lambda^\star)=0,\qquad
h^\star:=h(\theta^\star,\lambda^\star)<-h_{\min}.
\]

Then, for any fixed $\epsilon>0$, there exists $\bar{\eta}_s>0$ such
that, for every $0<\eta_s<\bar{\eta}_s$, the coupled Flow-Lag mean
dynamics are locally exponentially stable around
\[
z_\epsilon^\star
=
\left(
\theta^\star,\,
\lambda^\star+\eta_s\frac{\epsilon}{h^\star},\,
\lambda^\star
\right).
\]
where the second and third components denote the standard and revised
multipliers, respectively. Consequently,
\[
\theta_k\to\theta^\star,\qquad
\widetilde{\lambda}_k\to\lambda^\star,\qquad
\lambda_k\to
\lambda^\star+\eta_s\frac{\epsilon}{h^\star}.
\]
Thus, a fixed response margin changes only the steady-state offset
between the standard and revised multipliers, while preserving the
limiting active KKT policy and revised multiplier.
\end{proposition}

\begin{proof}
Let
\[
\xi(\theta):=\frac{J_C(\theta)-d}{d},
\qquad
r(\theta,\widetilde{\lambda})
:=
-\frac{S(\theta,\widetilde{\lambda})+\epsilon}
{h(\theta,\widetilde{\lambda})}.
\]
In the informative-response regime, the mean Flow-Lag dynamics are
\[
\theta^+=\theta+U(\theta,\widetilde{\lambda}),\qquad
\lambda^+=\lambda+\eta_\lambda \xi(\theta),\qquad
\widetilde{\lambda}^+=\lambda^+
+\eta_s r(\theta,\widetilde{\lambda}).
\]

Consider
\[
z_\epsilon^\star
=
\left(
\theta^\star,
\lambda_{\mathrm{standard}}^\star,
\lambda^\star
\right),
\qquad
\lambda_{\mathrm{standard}}^\star
=
\lambda^\star+\eta_s\frac{\epsilon}{h^\star}.
\]
At the active KKT point,
\[
U(\theta^\star,\lambda^\star)=0,\qquad
\xi(\theta^\star)=0,\qquad
S(\theta^\star,\lambda^\star)=0.
\]
Hence
\[
\theta^+=\theta^\star,\qquad
\lambda^+=\lambda_{\mathrm{standard}}^\star,
\]
and
\[
\widetilde{\lambda}^+
=
\lambda_{\mathrm{standard}}^\star
-\eta_s\frac{\epsilon}{h^\star}
=
\lambda^\star.
\]
Thus $z_\epsilon^\star$ is a fixed point.
It remains to establish local stability. When $\eta_s=0$,
$\widetilde{\lambda}^+=\lambda^+$. Defining
$e:=\widetilde{\lambda}-\lambda$ therefore gives $e^+=0$.
Consequently, the joint linearization has the eigenvalues of the
underlying standard primal--dual linearization together with one
additional eigenvalue at zero. By assumption, the former is Schur
stable, and hence the full Jacobian at $\eta_s=0$ is also Schur stable.

For $\eta_s>0$, the response-aware term is a continuously
differentiable perturbation of this stable system. Since
$|h^\star|\ge h_{\min}>0$, its Jacobian remains finite, and the joint
Jacobian satisfies
\[
M_{\eta_s}=M_0+\mathcal{O}(\eta_s).
\]
By continuity of the eigenvalues with respect to the matrix entries,
there exists $\bar{\eta}_s>0$ such that
\[
\rho(M_{\eta_s})<1,
\qquad
0<\eta_s<\bar{\eta}_s.
\]
Therefore $z_\epsilon^\star$ is locally exponentially stable.

It follows that
\[
\theta_k\to\theta^\star,
\qquad
\widetilde{\lambda}_k\to\lambda^\star,
\qquad
\lambda_k\to
\lambda^\star+\eta_s\frac{\epsilon}{h^\star}.
\]
Since $h^\star<0$,
\[
\widetilde{\lambda}^\star-\lambda_{\mathrm{nom}}^\star
=
\frac{\eta_s\epsilon}{|h^\star|}.
\]
Thus the fixed response margin induces only a steady-state offset
between the nominal and effective multipliers, while preserving the
active KKT policy and effective multiplier.
\end{proof}

\section{Experimental Setup}
\label{app:experimental_setup}

We evaluate Flow-Lag on eight continuous-control safety tasks from two
complementary benchmark families: four velocity-constrained locomotion
tasks from Safe MuJoCo and four navigation tasks from Safety-Gymnasium.
Unless otherwise stated, all online methods are trained with five random
seeds, $\{111,112,113,114,115\}$, and use the same episodic safety budget $d=25$.
We additionally use an analytically solvable CMDP to isolate and validate
the proposed endpoint-response mechanism.

\subsection{Benchmark Environments}
\label{app:experimental_details}

\paragraph{Safe MuJoCo velocity-control tasks.}
We consider four locomotion environments:
\textbf{HalfCheetah}, \textbf{Walker2d}, \textbf{Ant}, and
\textbf{Swimmer}.
The agent receives the standard task reward associated with forward
locomotion and control, while safety is imposed through a velocity-based
constraint.
The episodic cost accumulates violations of the prescribed velocity
limit, creating a direct trade-off between fast locomotion and safe
behavior.
The exact environment IDs are listed in
Table~\ref{tab:safe_mujoco_envs}.

\begin{table}[t]
    \centering
    \caption{Safe MuJoCo velocity-control environments used in our experiments.}
    \label{tab:safe_mujoco_envs}
    \begin{tabular}{ll}
        \toprule
        Agent & Environment ID \\
        \midrule
        HalfCheetah & \texttt{SafetyHalfCheetahVelocity-v0} \\
        Walker2d    & \texttt{SafetyWalker2dVelocity-v0} \\
        Ant         & \texttt{SafetyAntVelocity-v1} \\
        Swimmer     & \texttt{SafetySwimmerVelocity-v1} \\
        \bottomrule
    \end{tabular}
\end{table}

\paragraph{Safety-Gymnasium navigation tasks.}
We further consider four navigation environments:
\textbf{CarButton1}, \textbf{PointButton1},
\textbf{CarGoal1}, and \textbf{PointButton2}.
These tasks cover two robot embodiments, \emph{Car} and \emph{Point},
and two task families, \emph{Goal} and \emph{Button}.
Goal tasks reward progress toward and successful arrival at a target,
whereas Button tasks require the agent to navigate to and interact with
a designated button.
Cost is generated by environment-defined unsafe interactions,
such as contacts with hazards or incorrect objects.
Thus, these tasks require the agent to maximize task completion reward
while avoiding unsafe contacts during navigation.

\begin{table}[t]
    \centering
    \caption{Safety-Gymnasium navigation environments used in our experiments.}
    \label{tab:safety_gym_envs}
    \begin{tabular}{ll}
        \toprule
        Task & Environment ID \\
        \midrule
        CarButton1   & \texttt{SafetyCarButton1-v0} \\
        PointButton1 & \texttt{SafetyPointButton1-v0} \\
        CarGoal1     & \texttt{SafetyCarGoal1-v0} \\
        PointButton2 & \texttt{SafetyPointButton2-v0} \\
        \bottomrule
    \end{tabular}
\end{table}

\paragraph{Diagnostic analytic CMDP.}
In addition to the benchmark environments, we construct a minimal
analytically solvable CMDP to study multiplier response and endpoint
sensitivity in isolation.
The problem consists of a single decision with two-dimensional action
$a=(a_1,a_2)\in\mathbb{R}^2$, with
\begin{equation}
    r(a)
    =
    -\frac{1}{2}
    \left[
        (a_1-1)^2+(a_2-1)^2
    \right],
    \qquad
    c(a)=a_1^2,
\end{equation}
and safety budget $d=0.25$.
The reward favors $a=(1,1)$, whereas the safety constraint requires
$|a_1|\leq0.5$.
The constrained optimum is therefore available in closed form:
\begin{equation}
    a^\star=(0.5,1),
    \qquad
    J_C^\star=0.25,
    \qquad
    J_R^\star=-0.125,
    \qquad
    \lambda^\star=0.5.
\end{equation}

The policy transports $z\sim\mathcal{N}(0,I)$ through eight explicit
Euler steps,
\begin{equation}
    x_{j+1}
    =
    x_j+\frac{1}{8}v_j(x_j),
    \qquad
    v_j(x)=w_j\odot x+b_j,
\end{equation}
using learnable diagonal affine velocity fields.
We initialize
$w_j=(-2,-2)$ and $b_j=(0.45,0)$, producing a feasible but
reward-suboptimal initial policy.

Because this environment removes long-horizon credit assignment,
state-distribution shift, and critic approximation, its exact solution
provides a controlled reference for evaluating multiplier response,
endpoint sensitivity, and safety-correction dynamics.

\subsection{Methods and Baselines}
\label{app:baselines}

We evaluate two instantiations of our method with different flow RL
backbones.
The default \textbf{Flow-Lag} uses FPO as the flow-policy optimization
backbone and is used for all from-scratch experiments.
We additionally consider \textbf{Flow-Lag-$\pi_{RL}$}, which integrates
the same response-aware primal--dual mechanism with $\pi_{RL}$ for
fine-tuning pretrained flow policies.
For the main from-scratch experiments, we compare against five
representative safe-RL baselines: FPO-Lag, PPO-Lag, CSPO, ALGD, and
Epi-Flow.
For the fine-tuning experiment, Flow-Lag-$\pi_{RL}$ is compared against
the corresponding $\pi_{RL}$-Lag baseline.

\paragraph{Flow-Lag-$\pi_{RL}$ (Ours).}
To evaluate whether the proposed mechanism generalizes beyond FPO, we
also integrate Flow-Lag with $\pi_{RL}$ ODE version.
Unlike the default Flow-Lag setting, which trains a flow policy from
scratch, this variant is used to fine-tune a pretrained stochastic flow
policy.
The underlying $\pi_{RL}$ optimizer retains its path-space PPO-style
update, while the same endpoint-response signal is used to adapt the
revised multiplier and calibrate the realized update.
We compare this variant with $\pi_{RL}$-Lag, which applies a standard
violation-driven Lagrangian update to the same $\pi_{RL}$ backbone.

\paragraph{FPO-Lag.}
FPO-Lag \citep{fpo} is the closest baseline to our default method.
It uses the same FPO backbone as Flow-Lag, but combines reward and cost
advantages using a standard violation-driven Lagrange multiplier without
endpoint-response feedback.
FPO constructs a PPO-style surrogate from changes in the
conditional-flow-matching objective rather than from an explicit
endpoint likelihood.

We use $8$ flow integration steps and $8$ Monte Carlo samples for the
conditional-flow-matching surrogate.
The actor uses hidden width $256$ and learning rate
$3\times10^{-4}$, while the reward and cost critics use learning rate
$10^{-3}$.
We use discount factor $\gamma=0.99$ and GAE \citep{GAE} parameter
$\lambda_{\mathrm{GAE}}=0.95$.

\paragraph{PPO-Lag.}
PPO-Lag is a conventional primal--dual baseline with a Gaussian actor.
The actor is optimized using the PPO clipped surrogate, with reward and
cost advantages combined through a dynamically updated Lagrange
multiplier.
The multiplier increases when mean episodic cost exceeds the safety
budget and decreases otherwise.
We use a PPO clipping coefficient of $0.2$, while the remaining shared
on-policy optimization settings are aligned with the flow-policy
baselines.

\paragraph{CSPO.}
We use a local expected-cost implementation of a CSPO-style sensitivity
correction.
The method augments the policy objective with a
sensitivity-weighted quadratic constraint correction,
\begin{equation}
    L_{\mathrm{actor}}
    =
    -L_R
    +
    s(t)
    \left[
        \lambda g(\theta)
        +
        \frac{\alpha}{2}
        w[g(\theta)]_+^2
    \right],
\end{equation}
where $g(\theta)$ denotes the expected-cost constraint residual and
\begin{equation}
    w
    \approx
    \frac{1}{\|\nabla g\|^2+\epsilon}.
\end{equation}
The sensitivity weight is clipped and stabilized with an exponential
moving average.

We set $\alpha=0.3$.
Training begins with a $100$k-step reward-only warm start followed by a
$100$k-step linear safety ramp.
For Safe MuJoCo, the actor uses a full-batch update with minibatch size
$4096$.
We therefore refer to this baseline as our local expected-cost CSPO
implementation rather than an unmodified external implementation.

\paragraph{ALGD.}
ALGD is a diffusion-policy safe-RL baseline that combines a diffusion
actor with reward and cost critics and constructs a
Lagrangian-guided target action distribution.
Its target score is estimated from multiple sampled alternative actions,
introducing an additional Monte Carlo distribution-estimation step.
We use the vendored official ALGD implementation and retain its network
architecture, critic structure, and diffusion-guidance objective.
The policy uses $5$ diffusion steps, $4$ score Monte Carlo samples, and
a cost-critic ensemble of size $4$.

Our ALGD experiments use a compute-reduced optimization schedule.
Each seed collects the same environment-interaction budget as the other
online methods, but performs one replay-gradient update every $2$
environment steps.
The first $5{,}000$ environment steps use random exploration, with batch
size $256$ and replay capacity $10^6$.

\paragraph{Epi-Flow.}
Epi-Flow is an offline flow-based safe-RL baseline based on an epigraph
formulation.
It jointly learns reward, safety, and auxiliary epigraph value functions
together with a conditional flow policy from a fixed offline dataset.
During deployment, the method searches for a feasible epigraph variable,
samples candidate flow actions, and selects the candidate with the
largest auxiliary safety value.

For each environment, we construct one shared dataset containing
$10^6$ transitions collected from a mixture of FPO-Lag behavior
policies and random actions.
The five training seeds use the same dataset but independently
initialize all learned components.
Training consists of $50$k value-function updates and $50$k flow-policy
updates, with batch size $256$, discount factor $0.99$, expectile
parameter $0.9$, target-network EMA coefficient $0.005$, and $5$ flow
steps.

For Safety-Gymnasium tasks, we construct a transition-level binary
safety label from the environment-reported cost: transitions with zero
cost receive a positive safety label, while transitions with nonzero
cost receive a negative label.
This transition-level objective differs from the expected episodic-cost
constraint used by the online methods.
Accordingly, Epi-Flow should be interpreted as a complementary offline
reference rather than a strictly matched online baseline.

\begin{table*}[t]
    \centering
    \caption{
        Method-specific hyperparameters and implementation details
        for all baselines. 
    }
    \label{tab:baseline_hparams}
    \small
    \setlength{\tabcolsep}{5pt}
    \renewcommand{\arraystretch}{1.15}
    \begin{tabularx}{\textwidth}{l l X}
        \toprule
        Method & Hyperparameter & Value \\
        \midrule

        \multirow{3}{*}{FPO-Lag}
            & Flow integration steps & $8$ \\
            & Flow-matching Monte Carlo samples & $8$ \\
            & Policy clipping coefficient & $0.2$ \\
        \midrule

        \multirow{4}{*}{$\pi_{RL}$-Lag}
            & Path-ratio formulation & State-conditioned, non-joint \\
            & Stochastic flow steps & $8$ \\
            & Flow noise standard deviation & $0.5$ \\
            & Policy clipping coefficient & $0.2$ \\
        \midrule

        PPO-Lag
            & Policy clipping coefficient & $0.2$ \\
        \midrule

        \multirow{6}{*}{CSPO}
            & Quadratic correction coefficient $\alpha_{\mathrm{CSPO}}$
                & $0.3$ \\
            & Reward-only warm-up & $100{,}000$ environment steps \\
            & Safety-ramp duration & $100{,}000$ environment steps \\
            & Safety-ramp schedule & Linear \\
            & Actor minibatch size (Safe MuJoCo) & $4096$ (full batch) \\
            & Sensitivity stabilization
                & Gradient-based weighting, clipping, and EMA \\
        \midrule

        \multirow{7}{*}{ALGD}
            & Implementation & Vendored official implementation \\
            & Diffusion steps & $5$ \\
            & Score Monte Carlo samples & $4$ \\
            & Cost-critic ensemble size & $4$ \\
            & Random-exploration steps & $5{,}000$ \\
            & Replay batch size / capacity & $256$ / $10^6$ \\
            & Replay-gradient frequency & One update every $2$ environment steps \\
        \midrule

        \multirow{8}{*}{Epi-Flow}
            & Training protocol & Offline \\
            & Offline dataset size & $10^6$ transitions per environment \\
            & Value-function updates & $50{,}000$ \\
            & Flow-policy updates & $50{,}000$ \\
            & Batch size & $256$ \\
            & Discount factor $\gamma$ & $0.99$ \\
            & Expectile parameter & $0.9$ \\
            & Target-network EMA coefficient & $0.005$ \\
            & Flow steps / candidate actions & $5$ / $8$ \\
        \bottomrule
    \end{tabularx}
\end{table*}
The CSPO implementation does not use all of these actor-update settings:
for Safe MuJoCo it uses a full-batch actor update with batch size
$4096$, together with the $100$k reward-only warm start and $100$k
linear safety ramp described above. ALGD follow its respective
implementation-specific optimization procedures.

\section{Additional Experimental Results}
\begin{figure*}[t]
    \centering
    \includegraphics[width=\textwidth]{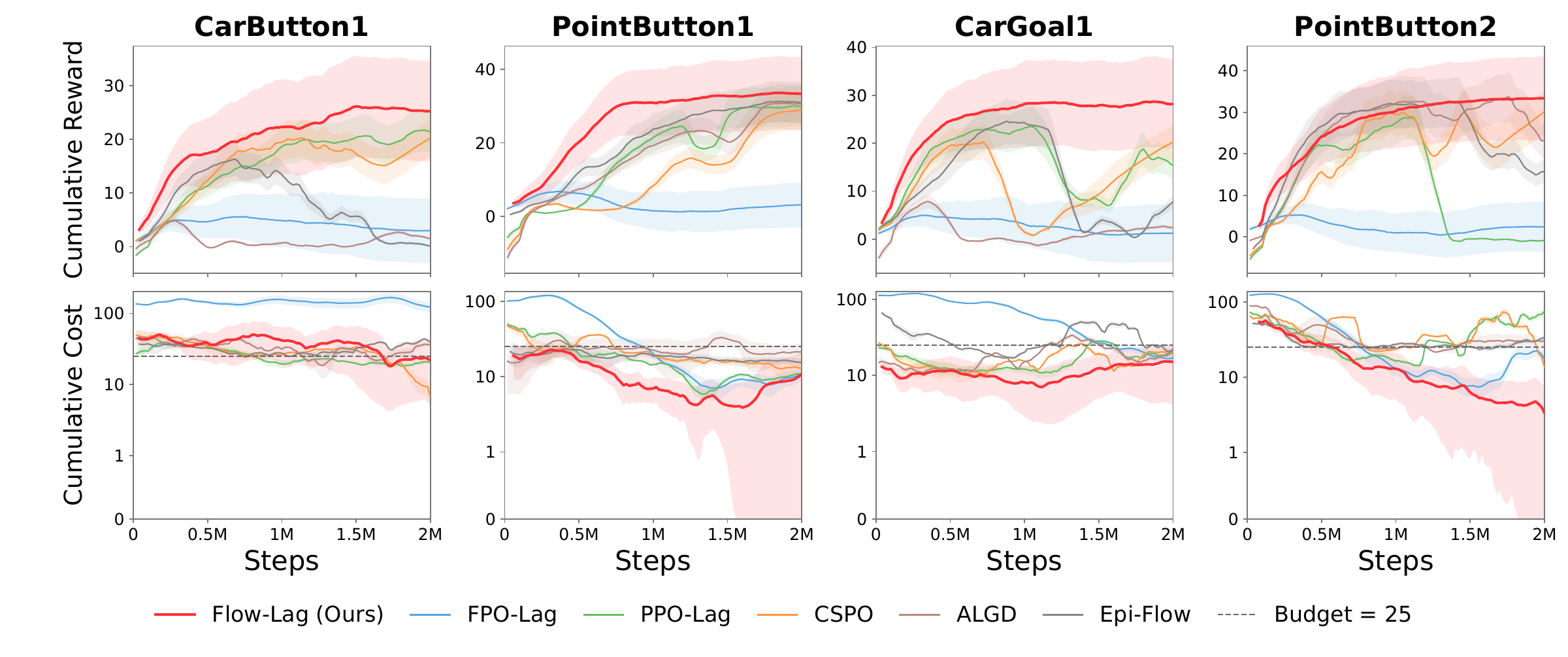}
    \vspace{-20pt}
    \caption{
    Safety-Gymnasium results.
    Cumulative reward and cost on navigation tasks.
    }
    \label{fig:navigation_main}
\end{figure*}

\begin{figure}[!htb]
    \vspace{-0.4em}
    \centering
    \includegraphics[width=0.8\linewidth]
    {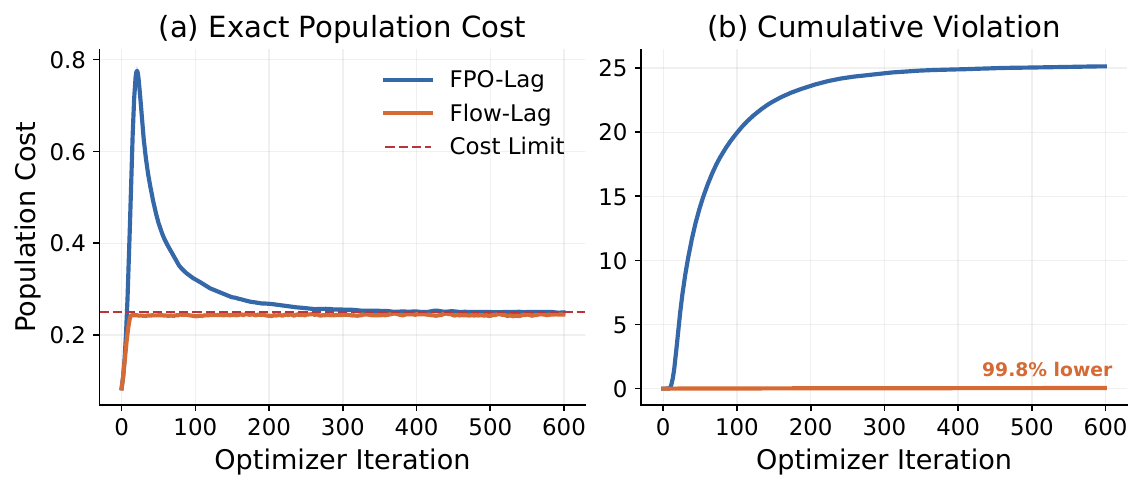}
    \vspace{-10pt}
    \caption{
    \textbf{Analytic CMDP.}
    Flow-Lag reduces cumulative violation by $99.8\%$ while converging
    near the active constraint boundary.
    }
    \label{fig:analytic_dynamics}
    \vspace{-0.6em}
\end{figure}


\begin{figure}[!htb]
    \centering
    \includegraphics[width=0.9\linewidth]
    {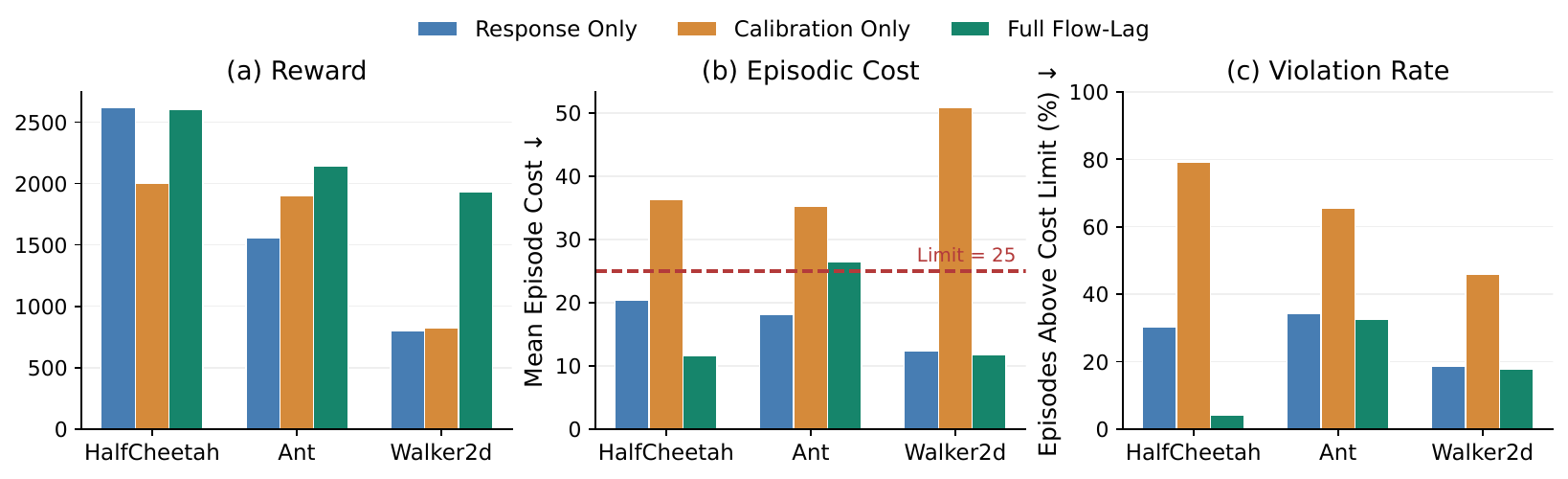}
    \caption{Component ablation.}
    \label{fig:q4}
\end{figure}


\subsection{Q5. Endpoint sensitivity}
\begin{figure}[!htb]
    \vspace{-0.8em}
    \centering
    \includegraphics[width=0.8\linewidth]
    {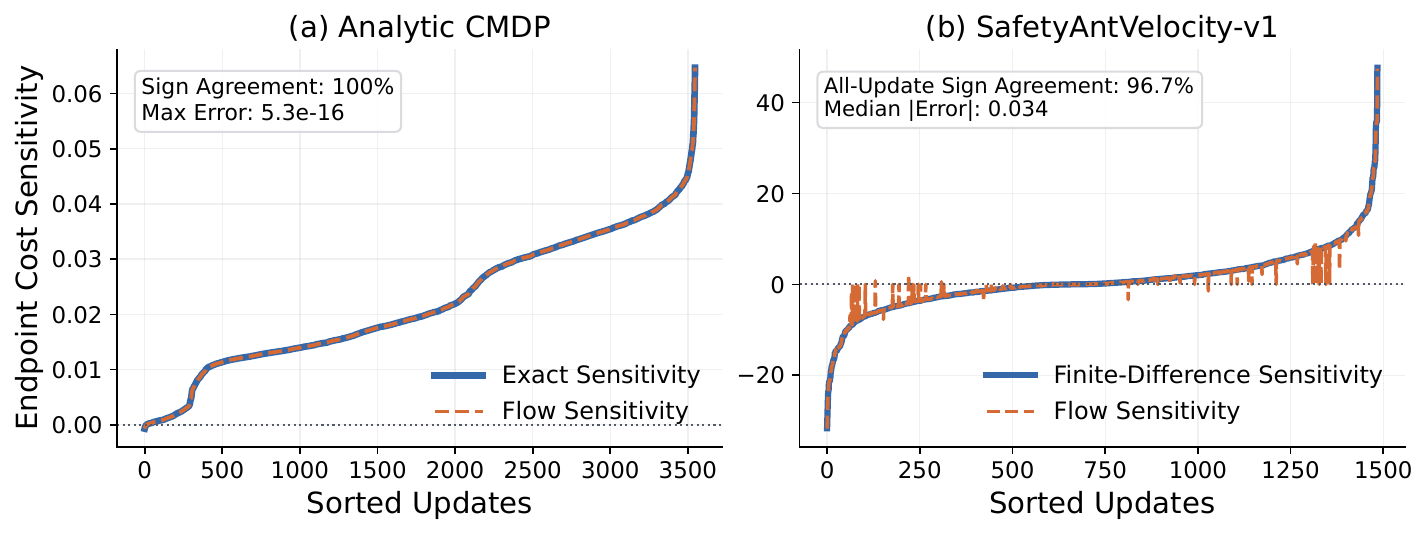}
    \caption{
Endpoint sensitivity validation.
    }
    \label{fig:sensitivity_validation}
    \vspace{-0.6em}
\end{figure}

Fig.~\ref{fig:sensitivity_validation} evaluates whether the proposed flow sensitivity correctly captures the endpoint cost response of the realized policy update.
In the analytic CMDP, the estimated sensitivity matches the exact
derivative to numerical precision, achieving nearly \textbf{100\% sign agreement}.
On SafetyAntVelocity, where no closed-form derivative is available, we
compare against finite-difference estimates and obtain
\textbf{96.7\% sign agreement} with a median absolute error of \textbf{0.034}.
Here, sign agreement measures the fraction of policy updates for which the estimated and reference sensitivities have the same sign. A negative sign indicates that the realized update locally decreases endpoint cost, whereas a positive sign indicates the opposite. This directional information is particularly important for Flow-Lag,
since it determines whether a safety correction is effective and whether
multiplier adaptation or update calibration should be applied. The high agreement in both settings therefore confirms that the proposed sensitivity provides a reliable signal for response-aware safety control.

\subsection{Computational Overhead}
\label{app:computational_overhead}

We evaluate the computational overhead of Flow-Lag
relative to FPO-Lag across four Safe MuJoCo environments
using five random seeds per environment, resulting in
40 runs in total. Both methods use matched actor
architectures, rollout settings, batch sizes, and
optimizer configurations.

We measure the wall-clock training time per iteration,
excluding evaluation and the first two warm-up
iterations. For each environment and seed, the
computational overhead ratio is defined as
$$
r_{\mathrm{time}}
=
\frac{T_{\mathrm{Flow\text{-}Lag}}}
{T_{\mathrm{FPO\text{-}Lag}}},
$$
where $T$ denotes the median training time per
iteration.

\begin{table}[!htb]
\centering
\caption{Computational overhead of Flow-Lag relative to
FPO-Lag.}
\label{tab:computational_overhead}
\small
\setlength{\tabcolsep}{8pt}
\begin{tabular}{lcccc}
\hline
\textbf{Environment} &
\textbf{FPO-Lag (s/iter)} &
\textbf{Flow-Lag (s/iter)} &
\textbf{Median overhead} &
\textbf{Mean overhead} \\
\hline
HalfCheetah & 5.00 & 5.18 & +3.36\% & +4.03\% \\
Walker2d    & 6.42 & 6.57 & +1.79\% & +2.59\% \\
Ant         & 9.01 & 9.24 & +2.26\% & +2.42\% \\
Swimmer     & 5.19 & 5.32 & +2.22\% & +2.69\% \\
\hline
\textbf{Overall} & -- & -- &
\textbf{+3.08\%} & \textbf{+2.93\%} \\
\hline
\end{tabular}
\end{table}

As shown in Table~\ref{tab:computational_overhead},
Flow-Lag incurs a median paired overhead of 3.08\%
and a mean paired overhead of 2.93\% across
20 matched comparisons. The aggregate wall-clock
overhead, computed from the total measured training
times, is only 2.82\%.

We additionally measure process-level peak GPU memory
and CPU resident set size (RSS) using three paired seeds
per environment in Table \ref{tab:memory_overhead}.
Unlike framework-level memory allocation statistics,
these measurements capture the actual peak memory
consumption of the training processes, including
the CUDA context.

\begin{table*}[t]
\centering
\caption{Process-level peak memory comparison between
FPO-Lag and Flow-Lag. Memory values
are reported in MiB.}
\label{tab:memory_overhead}
\small
\setlength{\tabcolsep}{6pt}
\begin{tabular}{lcccccc}
\hline
\textbf{Environment} &
\textbf{FPO GPU} &
\textbf{Flow GPU} &
\textbf{GPU Overhead} &
\textbf{FPO CPU RSS} &
\textbf{Flow CPU RSS} &
\textbf{CPU Overhead} \\
\hline
HalfCheetah & 324 & 332 & +2.47\% &
1213.9 & 1205.8 & -0.66\% \\
Walker2d & 324 & 332 & +2.47\% &
1204.5 & 1203.6 & -0.07\% \\
Ant & 324 & 334 & +3.09\% &
1219.5 & 1214.7 & -0.37\% \\
Swimmer & 308 & 314 & +1.95\% &
1199.7 & 1208.9 & +0.77\% \\
\hline
\textbf{Overall Mean} &
-- & -- & \textbf{+2.50\%} &
-- & -- & -- \\
\hline
\end{tabular}
\end{table*}

As shown in Table~\ref{tab:memory_overhead},
Flow-Lag introduces an average GPU memory overhead
of only $2.50\%$, corresponding to approximately
$6$--$10$ MiB of additional peak memory.
CPU memory consumption remains essentially unchanged,
with differences below $1\%$ across all environments.

The additional computational cost is limited for
two reasons. First, Flow-Lag does not require
additional rounds of policy optimization beyond
the underlying FPO training procedure. Second,
endpoint sensitivity is computed through automatic
differentiation on a fixed calibration batch,
without additional environment interactions or
rollouts.

Overall, Flow-Lag introduces only a modest
increase in training time while achieving
improved reward--safety performance.

\section{Flow-Lag and Backbone Algorithms}
\label{app:algorithm}

\subsection{FPO-Lag Algorithm}

Algorithm \ref{alg:fpo_backbone} summarizes the FPO-Lag procedure used
in our from-scratch experiments. It estimates reward
and cost advantages using separate value critics,
combines them through the standard Lagrange multiplier,
and optimizes the flow policy using the clipped
conditional-flow-matching surrogate. The multiplier
is updated based on episodic constraint violations,
without endpoint-response feedback.

\begin{algorithm}[t]
\caption{FPO-Lag: Critic and Actor Updates}
\label{alg:fpo_backbone}
\begin{algorithmic}[1]
\REQUIRE Collected trajectories $\mathcal D=\{(s_t,a_t,x_t,r_t,c_t,d_t)\}$ where $d_t$ denotes the episode termination indicator,
actor $\theta$, critics $V_R,V_C,Q_C$,
Lagrange multiplier $\lambda$

\STATE Compute reward and cost TD residuals:
\[
\begin{aligned}
\delta_t^R
&=r_t+\gamma(1-d_t)V_R(s_{t+1})-V_R(s_t),\\
\delta_t^C
&=c_t+\gamma(1-d_t)V_C(s_{t+1})-V_C(s_t).
\end{aligned}
\]
\STATE Compute reward and cost advantages using GAE:
\[
\begin{aligned}
\hat A_t^R
&=\delta_t^R+
\gamma\lambda_{\mathrm{GAE}}(1-d_t)\hat A_{t+1}^R,\\
\hat A_t^C
&=\delta_t^C+
\gamma\lambda_{\mathrm{GAE}}(1-d_t)\hat A_{t+1}^C.
\end{aligned}
\]

\STATE Construct value regression targets:
\[
y_t^R=\hat A_t^R+V_R(s_t),\qquad
y_t^C=\hat A_t^C+V_C(s_t).
\]

\STATE Compute discounted cost-to-go:
\[
G_t^C=\sum_{j=t}^{T-1}\gamma^{j-t} c_j.
\]

\FOR{each critic optimization epoch}
    \STATE Update $V_R$, $V_C$ and $Q_C$ by minimizing
    \[
    \mathcal L_{V_R}
    =\mathbb E_t
    \left[
    \left(\frac{V_R(s_t)-y_t^R}{\sigma_R + \varepsilon}\right)^2
    \right], \quad \sigma_R=\operatorname{Std}(V^R).
    \]

    \[
    \mathcal L_{V_C}
    =\mathbb E_t
    \left[
    \left(\frac{V_C(s_t)-y_t^C}{\sigma_C + \varepsilon}\right)^2
    \right], \quad \sigma_C=\operatorname{Std}(V_C).
    \]

    \[
    \mathcal L_{Q_C}
    =\mathbb E_t
    \left[
    \left(\frac{Q_C(s_t,a_t)-G_t^C}{\sigma_Q+\varepsilon}\right)^2
    \right], \quad \sigma_Q=\operatorname{Std}(Q_C).
    \]
    where $\varepsilon>0$ is a small constant for numerical stability.
\ENDFOR

\STATE Normalize reward and cost advantages and form
\[
\hat A_t^{\mathrm{Lag}}
=
\frac{
\bar A_t^R/\sigma_R
-\lambda\bar A_t^C/\sigma_C
}{1+\lambda}.
\]

\FOR{each actor optimization epoch}
    \STATE Sample $\epsilon\sim\mathcal N(0,I)$
    and $u\sim U(0,1)$.

    \STATE Construct the flow-matching sample:
    \[
    x^u=(1-u)\epsilon+ux_t,\qquad
    v^*=x_t-\epsilon.
    \]

    \STATE Compute conditional flow-matching loss:
    \[
    \ell_\theta^{\mathrm{CFM}}
    =\|v_\theta(s_t,x^u,u)-v^*\|_2^2.
    \]

    \STATE Construct the surrogate ratio:
    \[
    r_\theta=
    \exp\left(
    \operatorname{clip}
    (\ell_{\mathrm{old}}-\ell_\theta^{\mathrm{CFM}},
    -20,20)
    \right).
    \]

    \STATE Update $\theta$ by minimizing
    \[
    \mathcal L_{\mathrm{FPO}}
    =-\mathbb E_t\left[
    \min\left(
    r_\theta\hat A_t^{\mathrm{Lag}},
    \operatorname{clip}
    (r_\theta,1-\varepsilon,1+\varepsilon)
    \hat A_t^{\mathrm{Lag}}
    \right)\right].
    \]
\ENDFOR

\RETURN Updated actor $\theta$ and critics
$V_R,V_C,Q_C$.
\end{algorithmic}
\end{algorithm}

\subsection{$\pi_{RL}$-Lag Algorithm}

Algorithm \ref{alg:pirl_backbone} summarizes the $\pi_{\mathrm{RL}}$-Lag
procedure used for fine-tuning pretrained flow policies.
It follows the original $\pi_{\mathrm{RL}}$ optimization
using stochastic flow-transition ratios and PPO-style
clipping, while incorporating cost advantages through
a standard Lagrangian formulation. This provides
the corresponding baseline for Flow-Lag-$\pi_{\mathrm{RL}}$,
without response-aware multiplier adaptation.

\begin{algorithm}[t]
\caption{$\pi_{\mathrm{RL}}$-Lag:
Critic and Actor Updates}
\label{alg:pirl_backbone}
\begin{algorithmic}[1]
\REQUIRE Collected trajectories $\mathcal D=\{(s_t,a_t,x_t,r_t,c_t,d_t)\}$ where $d_t$ denotes the episode termination indicator,
stored flow paths and transition log-probabilities,
actor $\theta$, critics $V_R,V_C$,
Lagrange multiplier $\lambda$

\STATE Compute reward and cost TD residuals:
\[
\begin{aligned}
\delta_t^R
&=r_t+\gamma(1-d_t)V_R(s_{t+1})-V_R(s_t),\\
\delta_t^C
&=c_t+\gamma(1-d_t)V_C(s_{t+1})-V_C(s_t).
\end{aligned}
\]
\STATE Compute reward and cost advantages using GAE:
\[
\begin{aligned}
\hat A_t^R
&=\delta_t^R+
\gamma\lambda_{\mathrm{GAE}}(1-d_t)\hat A_{t+1}^R,\\
\hat A_t^C
&=\delta_t^C+
\gamma\lambda_{\mathrm{GAE}}(1-d_t)\hat A_{t+1}^C.
\end{aligned}
\]

\STATE Construct value regression targets:
\[
y_t^R=\hat A_t^R+V_R(s_t),\qquad
y_t^C=\hat A_t^C+V_C(s_t).
\]

\STATE Standardize reward and cost advantages:
\[
\tilde A_t^R=
\frac{\hat A_t^R-\mu_R}{\sigma_R+\varepsilon},
\quad
\tilde A_t^C=
\frac{\hat A_t^C-\mu_C}{\sigma_C+\varepsilon}.
\]

\STATE Here, $\mu_R,\mu_C$ and $\sigma_R,\sigma_C$
denote the means and standard deviations of the
reward and cost advantages, respectively;
$\varepsilon>0$ is a small constant for numerical stability.

\STATE Form the Lagrangian advantage:
\[
\hat A_t^{\mathrm{Lag}}
=
\frac{\tilde A_t^R-\lambda\tilde A_t^C}
{1+\lambda}.
\]

\FOR{each optimization epoch}
    \STATE Compute the value regression loss:
    \[
    \mathcal L_V
    =\frac12\mathbb E_t
    \left[
    (V_R(s_t)-y_t^R)^2
    +(V_C(s_t)-y_t^C)^2
    \right].
    \]

    \STATE Recompute the log-probability of the
    stored stochastic flow transition:
    \[
    \log p_\theta^{j^\star}
    =
    \log\mathcal N
    \left(
    x^{(j^\star+1)};
    \mu_\theta(s_t,x^{(j^\star)},t_{j^\star}),
    \sigma_{j^\star}^2I
    \right).
    \]

    \STATE Compute the stochastic transition ratio:
    \[
    r_\theta=
    \exp\left[
    \operatorname{clip}
    (\log p_\theta^{j^\star}
    -\log p_{\mathrm{old}}^{j^\star},
    -20,20)
    \right].
    \]

    \STATE Compute the clipped actor objective:
    \[
    \mathcal L_{\pi_{\mathrm{RL}}}
    =-\mathbb E_t\left[
    \min\left(
    r_\theta\hat A_t^{\mathrm{Lag}},
    \operatorname{clip}
    (r_\theta,1-\varepsilon,1+\varepsilon)
    \hat A_t^{\mathrm{Lag}}
    \right)\right].
    \]

    \STATE Jointly update actor and value critics
    by minimizing
    \[
    \mathcal L_{\mathrm{total}}
    =
    \mathcal L_{\pi_{\mathrm{RL}}}
    +\frac12\mathcal L_V.
    \]
\ENDFOR

\RETURN Updated actor $\theta$ and
critics $V_R,V_C$.
\end{algorithmic}
\end{algorithm}

\subsection{Flow-Lag Algorithm}
Algorithm~\ref{alg:flow_lag} summarizes the complete Flow-Lag procedure.
Flow-Lag treats the underlying flow RL optimizer as a modular backbone:
in our from-scratch experiments we use FPO, while in the fine-tuning
experiments we replace it with $\pi_{RL}$.
The response-aware multiplier adaptation and update calibration are
otherwise unchanged.

\begin{algorithm}[t]
\caption{Flow-Lag with a Generic Flow-RL Backbone}
\label{alg:flow_lag}
\begin{algorithmic}[1]

\REQUIRE Flow-policy parameters $\theta$;
reward value critic $V_R$;
cost value critic $V_C$;
endpoint cost critic $Q_C$;
cost budget $d$;
standard multiplier $\lambda$;
revised multiplier $\tilde{\lambda}$;
dual step size $\eta_\lambda$;
response step size $\eta_s$;
target response $\epsilon$;
response threshold $h_{\min}$;
multiplier probe $\delta_\lambda$;
calibration parameters $\beta,\alpha_{\max}$;
flow-RL backbone
$\mathcal{B}\in\{\mathrm{FPO},\pi_{RL}\}$.

\FOR{$k=0,1,2,\ldots$}

    \STATE Collect trajectories using the current flow policy
    $\pi_{\theta_k}$.

    \STATE Update $V_R$, $V_C$, and $Q_C$, and estimate
    reward and cost advantages
    $\widehat A_{R,k}$ and $\widehat A_{C,k}$.

    \STATE Compute the mean episodic cost $\bar J_{C,k}$.

    \STATE Update the standard multiplier $\lambda_{k+1}$
    using Eq.~\ref{eq:pd_multiplier}.

    \STATE
    \textbf{Flow-policy optimization backbone:}
    \[
    \theta_k^+
    \leftarrow
    \textsc{FlowUpdate}
    \bigl(
        \theta_k,
        \tilde{\lambda}_k,
        \widehat A_{R,k},
        \widehat A_{C,k};
        \mathcal{B}
    \bigr).
    \]
    \COMMENT{
    $\mathcal{B}=\mathrm{FPO}$ for from-scratch training;
    $\mathcal{B}=\pi_{RL}$ (ODE) for fine-tuning.
    }

    \STATE Define
    \[
    \Delta\theta_k
    =
    \theta_k^+-\theta_k
    \]
    according to Eq.~\ref{eq:update_path}.

    \STATE Compute the endpoint cost proxy
    $\bar Q_{C,k}(1)$ and endpoint response $S_k$
    using Eq.~\ref{eq:flow_response}.

    \STATE Set $\alpha_k\leftarrow 1$.

    \IF{$k=0$}
        \STATE Initialize the revised multiplier:
        \[
        \tilde{\lambda}_{k+1}
        \leftarrow
        \lambda_{k+1}.
        \]

    \ELSE
        \STATE Estimate the multiplier--response gain
        $\widehat h_k$ using Eq.~\ref{eq:response_gain}.

        \IF{$\widehat h_k\le -h_{\min}$}

            \STATE Response remains informative; update
            $\tilde{\lambda}_{k+1}$
            using Eq.~\ref{eq:response_multiplier}.

        \ELSE

            \STATE Multiplier response is weak; apply a small probe:
            \[
            \tilde{\lambda}_{k+1}
            =
            \tilde{\lambda}_k+\delta_\lambda .
            \]

            \IF{$\bar Q_{C,k}(1)>d$ \AND $S_k<0$}

                \STATE Calibrate the cost-decreasing update
                using Eq.~\ref{eq:alpha_trial}.

            \ENDIF

        \ENDIF

    \ENDIF

    \STATE Apply the calibrated policy update:
    \[
    \theta_{k+1}
    =
    \theta_k+\alpha_k\Delta\theta_k .
    \]

\ENDFOR

\end{algorithmic}
\end{algorithm}

\section{Flow-Lag Hyperparameters}
\label{app:flowlag_hyperparameters}

Table~\ref{tab:flow_lag_hyperparameters} reports the main optimization
and response-controller hyperparameters used by Flow-Lag.
The endpoint response is estimated using a fixed cost critic on a
calibration batch sampled from the current rollout.

\begin{table}[t]
  \centering
  \caption{Flow-Lag hyperparameters.  Values separated by a slash denote the
  Safe MuJoCo and Safety-Gymnasium settings, respectively.}
  \label{tab:flow_lag_hyperparameters}
  \small
  \setlength{\tabcolsep}{4.5pt}
  \begin{tabularx}{\textwidth}{>{\raggedright\arraybackslash}Xcc}
    \toprule
    Hyperparameter & Safe MuJoCo & Safety-Gymnasium \\
    \midrule
    Cost limit $d$                                      & 25 & 25 \\
    Discount factor $\gamma$                            & 0.99 & 0.99 \\
    GAE parameter $\lambda_{\mathrm{GAE}}$              & 0.95 & 0.95 \\
    Number of parallel environments                     & 16 & 20 \\
    Rollout horizon per environment                     & 1,000 & 1,000 \\
    Actor update epochs                                 & 4 & 3 \\
    Critic update epochs                                & 10 & 10 \\
    Minibatch size                                      & 1,024 & 512 \\
    Actor learning rate                                 & $3\times10^{-4}$ & $1\times10^{-4}$ \\
    Critic learning rate                                & $1\times10^{-3}$ & $3\times10^{-4}$ \\
    Actor optimizer                                     & Adam \citep{Adam} & Adam \\
    Critic optimizer                                    & Adam & Adam \\
    Gradient-norm limit                                 & 1.0 & 1.0 \\
    FPO clipping coefficient                            & 0.2 & 0.05 \\
    Flow integration steps $K$                          & 8 & 8 \\
    Flow-matching samples per state                     & 8 & 8 \\
    Base distribution $p_0$                             & $\mathcal N(0,I)$ & $\mathcal N(0,I)$ \\
    Standard dual step size $\eta_\lambda$               & 0.01 & 0.01--0.035 \\
    Initial standard multiplier $\lambda_0$              & 0 & 0 \\
    Initial revised multiplier $\widetilde\lambda_0$ & 0 & 0 \\
    Target response magnitude $\epsilon$                    & 0.005 & 0.005 \\
    Response fallback step size $\eta_s$                & 0.02 & 0.02 \\
    Minimum reliable gain magnitude $h_{\min}$          & 0.1 & 0.1 \\
    Sensitivity calibration batch size                  & 2,048 & 2,048 \\
    Step-calibration coefficient $\beta$                & 0.8 & 0.8 \\
    Maximum displacement scale $\alpha_{\max}$          & 4 & 4 \\
    Observation normalization                           & No & Yes \\
    Cost-advantage normalization                        & No & Yes \\
    \bottomrule
  \end{tabularx}
\end{table}

The navigation dual learning rate is task dependent: we use $0.01$ for the
Button tasks and up to $0.035$ for the Goal tasks.  All other controller
parameters are shared across the navigation tasks.  
The flow actor consists of a state-context encoder and a velocity network.  
\begin{table}[!h]
  \centering
  \caption{Actor and critic architectures of Flow-Lag.  Here $d_s$ and $d_a$ are the
  observation and action dimensions.  ``$L\times W$'' denotes $L$ hidden
  layers of width $W$.}
  \label{tab:network_architectures}
  \small
  \setlength{\tabcolsep}{4pt}
  \begin{tabularx}{\textwidth}{l>{\raggedright\arraybackslash}Xcccl}
    \toprule
    Component & Input & MuJoCo hidden layers & Safety-Gym hidden layers
              & Activation & Output \\
    \midrule
    Context encoder $f_{\mathrm{ctx}}$
      & $\bar s\in\mathbb R^{d_s+1}$
      & $1\times64$ & $2\times64$ & Tanh & $e_s\in\mathbb R^{64}$ \\
    Velocity network $f_{\mathrm{vel}}$
      & $[e_s,x_\sigma,\sigma]\in\mathbb R^{64+d_a+1}$
      & $1\times64$ & $2\times64$ & Tanh & $\mathbb R^{d_a}$ \\
    Reward value $V_R$
      & $\bar s\in\mathbb R^{d_s+1}$
      & $2\times64$ & $2\times64$ & Tanh & scalar \\
    Cost value $V_C$
      & $\bar s\in\mathbb R^{d_s+1}$
      & $2\times64$ & $2\times64$ & Tanh & scalar \\
    Endpoint cost critic $Q_C$
      & $[\bar s,a]\in\mathbb R^{d_s+d_a+1}$
      & $2\times64$ & $2\times64$ & Tanh & scalar \\
    \bottomrule
  \end{tabularx}
\end{table}
All linear layers use orthogonal initialization \citep{exact}.  Hidden-layer weights use
gain $\sqrt{2}$ and zero biases. 

\end{document}

%% file: math_commands.tex
\usepackage{amsmath,amsfonts,bm}

\def\eqref#1{equation~\ref{#1}}

\def\1{\bm{1}}

\DeclareMathAlphabet{\mathsfit}{\encodingdefault}{\sfdefault}{m}{sl}
\SetMathAlphabet{\mathsfit}{bold}{\encodingdefault}{\sfdefault}{bx}{n}

